\documentclass{article}

\usepackage{microtype}
\usepackage{graphicx}
\usepackage{subcaption}
\usepackage{booktabs}
\usepackage{hyperref}

\usepackage[preprint]{icml2027}
\makeatletter
\renewcommand{\Notice@String}{\textit{Preprint.}}
\makeatother
\hypersetup{
  pdftitle={CR-PFN: In-Context Prediction of Cumulative Incidence under Competing Risks},
  pdfauthor={Jiayi Cheng, Xiang Gao, Chenqian Le, Yunshu Wu, Xupeng Chen, Michal Mankowski},
  pdfsubject={}}

\usepackage{amsmath}
\usepackage{amssymb}
\usepackage{mathtools}
\usepackage{amsthm}
\usepackage{array}
\usepackage{placeins}
\usepackage[capitalize,noabbrev]{cleveref}

\theoremstyle{plain}
\newtheorem{proposition}{Proposition}[section]

\graphicspath{{figures/}}
\newcommand{\crpfn}{CR-PFN}
\newcommand{\E}{\mathbb{E}}
\newcommand{\D}{\mathcal{D}}

\icmltitlerunning{CR-PFN: In-Context Prediction under Competing Risks}

\begin{document}

\twocolumn[
\icmltitle{CR-PFN: In-Context Prediction of\\ Cumulative Incidence under Competing Risks}

\begin{icmlauthorlist}
\icmlauthor{Jiayi Cheng}{nyu}
\icmlauthor{Xiang Gao}{nyu}
\icmlauthor{Chenqian Le}{nyu}
\icmlauthor{Yunshu Wu}{ucr}
\icmlauthor{Xupeng Chen}{nyu}
\icmlauthor{Michal Mankowski}{langone}
\end{icmlauthorlist}
\icmlaffiliation{nyu}{New York University, New York, NY, USA}
\icmlaffiliation{ucr}{University of California, Riverside, CA, USA}
\icmlaffiliation{langone}{NYU Langone Health, New York, NY, USA}
\icmlcorrespondingauthor{Jiayi Cheng}{jiayi.cheng@nyu.edu}

\icmlkeywords{Competing Risks, Survival Analysis, Prior-Data Fitted Networks, In-Context Learning, Tabular Foundation Models}

\vskip 0.3in
]

\printAffiliationsAndNotice{}

\begin{abstract}
When a subject can fail from one of several mutually exclusive causes, the quantity of interest is the cumulative incidence function (CIF) of each cause, but current competing-risk models are fitted to every dataset separately and are unreliable on small cohorts.
We present \crpfn{}, a prior-data fitted network that is trained on synthetic tasks only, reads the censored training rows of a new dataset as context, and returns coherent CIFs of two to six causes in one forward pass.
It combines a synthetic prior that draws all cause-specific hazards of a task from one formula with shared structure between causes, an output that places time and cause on one probability simplex, and exact closed-form training targets.
On 12 held-out datasets, \crpfn{} lowers the integrated Brier score of cause-specific Cox regression by 3.2\% (better on 10 of 12), and it is better than the single-event SurvivalPFN applied once per cause on all six metrics; the gain over Cox is concentrated on datasets with fewer than 1{,}600 training rows.
On single-event survival, the task of SurvivalPFN and SurvPFN, \crpfn{} has a lower integrated Brier score than these models on 39 and 38 of 44 datasets, and a 4.4M-parameter version, the size of SurvPFN, keeps this advantage.
\end{abstract}

\section{Introduction}
\label{sec:intro}

In many time-to-event problems a subject can fail from several causes, and the first event prevents the others.
A patient on a transplant list can die, receive a transplant, or be removed from the list.
The clinical quantity is the cumulative incidence function (CIF) of each cause, $F_k(t\mid x)=P(T\le t, J=k\mid x)$, where $T$ is the time of the first event and $J$ is its cause \citep{prentice1978analysis,putter2007tutorial}.

Competing-risk models are fitted per dataset.
Cause-specific Cox regression \citep{cox1972regression} and the Fine--Gray model \citep{fine1999proportional} are the standard tools; forests \citep{ishwaran2014random} and neural networks \citep{lee2018deephit,jeanselme2023neural} relax their assumptions.
Clinical cohorts are often small, and a cause can have only a few dozen events.
In this regime the flexible models overfit: in our experiments none of them has a better mean Brier score or C-index than Cox.

Tabular foundation models offer a different route.
A prior-data fitted network (PFN) is trained on synthetic datasets drawn from a prior and approximates the Bayesian posterior predictive distribution for a new dataset in one forward pass \citep{muller2022pfn,hollmann2023tabpfn,hollmann2025tabpfnv2}.
In 2026 the idea reached survival analysis with SurvivalPFN \citep{qi2026survivalpfn}, SurvPFN \citep{boehm2026survpfn}, Survival In-Context \citep{seletkov2026sic} and SurvICL \citep{alberge2026survicl}.
These models predict the time to a single type of event. None of them predicts cumulative incidence under competing risks.

We present \crpfn{}, a PFN for competing risks. Our contributions are as follows.
\begin{itemize}
\item \textbf{A synthetic prior for competing risks} (\cref{sec:prior}). One formula generates the cause-specific hazards of all causes of a task. Its hyperparameters control baseline shape, non-linear and time-varying effects, how much the causes share, how rare the rarest cause is, and a frailty that couples the causes. Sampling and the true CIF are exact.
\item \textbf{A joint output with exact targets} (\cref{sec:output,sec:targets}). The network returns one categorical distribution over cause-by-time cells and a survival tail. All CIFs come from the same simplex, are monotone, and sum with the survival function to one. Training uses the exact probability of every cell instead of sampled events.
\item \textbf{An evaluation on real data} (\cref{sec:experiments}). On 22 development and 12 held-out datasets, \crpfn{} has a better mean Brier score, discrimination and likelihood than cause-specific Cox and than SurvivalPFN applied once per cause. It does not win on datasets with more training rows than its context can hold. On the single-event task of the survival PFNs, with the same input, it is also better than SurvivalPFN and SurvPFN.
\item \textbf{An analysis of the gain} (\cref{sec:why}). A cause-label permutation, prior swaps with a fixed network and a 4.4M-parameter model show that \crpfn{} uses the cause information, that the prior is the largest single factor for error and calibration, and that the advantage over the single-event PFNs is not due to model size.
\end{itemize}

\section{Background and Related Work}

\paragraph{Competing risks.}
Let $\lambda_k(t\mid x)$ be the cause-specific hazard of cause $k\in\{1,\dots,K\}$, $\Lambda_k$ its integral, and $S(t\mid x)=\exp\{-\sum_j \Lambda_j(t\mid x)\}$ the probability of no event by time $t$.
The CIF is $F_k(t\mid x)=\int_0^t S(u\mid x)\,\lambda_k(u\mid x)\,du$, and $\sum_k F_k(t\mid x)+S(t\mid x)=1$.
The observable data are $(x, \min(T,C), J\cdot 1\{T\le C\})$ with a censoring time $C$.
The joint law of $(T,J)$ is identifiable from such data under conditionally independent censoring; the joint law of latent cause-specific times is not \citep{tsiatis1975nonidentifiability}.
Classical estimators are the Aalen--Johansen estimator \citep{aalen1978empirical}, cause-specific Cox regression \citep{cox1972regression,prentice1978analysis} and the Fine--Gray subdistribution model \citep{fine1999proportional}.
Learned models include competing-risk forests \citep{ishwaran2014random}, DeepHit \citep{lee2018deephit}, Neural Fine--Gray \citep{jeanselme2023neural} and gradient boosting with a proper scoring rule \citep{alberge2025survivalboost}.
All of them are fitted per dataset.

\paragraph{Prior-data fitted networks.}
A PFN minimizes the expected cross-entropy between its prediction for held-out rows and the labels, over datasets drawn from a prior. The minimizer is the posterior predictive distribution under that prior \citep{muller2022pfn,nagler2023statistical}.
TabPFN \citep{hollmann2023tabpfn,hollmann2025tabpfnv2,grinsztajn2025tabpfn25}, TabICL \citep{qu2025tabicl,qu2026tabiclv2} and TabDPT \citep{ma2025tabdpt} apply in-context learning to classification and regression, and ForecastPFN \citep{dooley2023forecastpfn} to forecasting.

\paragraph{Survival PFNs.}
SurvivalPFN \citep{qi2026survivalpfn} predicts the event-time distribution of right-censored single-event data. In the prior of its released model, a random network of the covariates gives the coefficients of a monotone Bernstein map from noise to the event time.
SurvPFN \citep{boehm2026survpfn} uses structural causal models with Weibull event times.
Survival In-Context \citep{seletkov2026sic} and SurvICL \citep{alberge2026survicl} follow the same single-event formulation; SurvICL names competing risks as future work.
We are not aware of a published in-context model for competing risks. \cref{app:compare} compares the two formulations.

\section{\crpfn{}}
\label{sec:model}

\crpfn{} is trained once on synthetic competing-risk tasks. At test time the censored training rows of a real dataset are the context, and the CIFs of new rows are read from one forward pass.

\subsection{One Simplex for Time and Cause}
\label{sec:output}

Each task has a context $\D=\{(x_i,y_i,\delta_i)\}_{i=1}^{n}$ with observed time $y_i$ and status $\delta_i\in\{0,1,\dots,K\}$ (0 is censoring), and query rows $x^\ast$.
\crpfn{} maps time to $z=(\log(1+t)-\mu)/\sigma_y$, where $\mu$ and $\sigma_y$ are the mean and standard deviation of $\log(1+y_i)$ in the context, and divides $z\in[-6,6)$ into $B=128$ bins.
For a query row the network returns one categorical distribution $q_\theta(c\mid x^\ast,\D)$ over
\begin{equation}
c\in\{(k,b):k\le K,\ b\le B\}\cup\{\text{tail}\},
\end{equation}
with $KB+1$ outcomes; the tail is the event ``no event before the last bin''.
Slots of causes that are absent from the task are masked before the softmax, so one network serves $K=2,\dots,6$.
The CIFs and the survival function are partial sums of the same vector:
\begin{equation}
\begin{aligned}
\hat F_k(t\mid x^\ast)&=\sum_{b:\,t_b\le t} q_\theta(k,b\mid x^\ast,\D),\\
\hat S(t\mid x^\ast)&=1-\sum_{k}\hat F_k(t\mid x^\ast).
\end{aligned}
\end{equation}
Monotonicity and $\sum_k\hat F_k+\hat S=1$ hold for every query row without a correction step.
The same vector also gives the probability that the first event is of cause $k$ and the expected time lost to each cause.

Training minimizes the expected cross-entropy between $q_\theta$ and the law of the latent first event $(T,J)$ of the query rows. The query target is not censored, because the simulator knows $(T,J)$; the context is censored. By the PFN argument \citep{muller2022pfn}, the minimizer is the posterior predictive distribution of $(T,J)$, discretized to the cells, under the prior of \cref{sec:prior}.

\subsection{A Prior over Joint Hazard Models}
\label{sec:prior}

A competing-risk prior has to specify how the causes relate to each other.
We use one formula for the log cause-specific hazard, on a log-time coordinate $s=\log(t/\tau)$ with a task time scale $\tau$:
\begin{equation}
\begin{aligned}
\log\lambda_k(t\mid x)={}&c_0+\log w_k-\log\tau+B_k(s)\\
&+\sigma\big[\sqrt{1-\nu}\,L_k(x)+\sqrt{\nu}\,N_k(x)\big]\\
&+\kappa\sigma\,R_k(s)\,V_k(x).
\end{aligned}
\label{eq:hazard}
\end{equation}
$w_k$ are cause shares; the share of the rarest cause can be as low as 1\%.
$B_k$ is a smooth random baseline (a linear term plus five Gaussian bumps), which contains Weibull, hump-shaped and bathtub hazards.
$L_k$ is a linear predictor, $N_k$ a small random network, and $R_kV_k$ a time-varying effect that breaks proportional hazards.
All discrete families are special cases of continuous hyperparameters; there is no mixture of named generators.

Three parts of the prior exist only because there are several causes.
\emph{(i) Shared effects.} The coefficient vector of cause $k$ is $\sqrt{\rho_c}\,\beta^{\mathrm{sh}}+\sqrt{1-\rho_c}\,\beta_k$, with $\rho_c\sim\mathrm{Beta}(2,2)$. A covariate can raise all hazards, or raise one and lower another.
\emph{(ii) Shared baselines.} $B_k=\rho_bB^{\mathrm{sh}}+\sqrt{1-\rho_b^2}\,B_k^{\mathrm{priv}}$ with $\rho_b\sim U(0,1)$.
\emph{(iii) Shared frailty.} An unobserved multiplier $Z\sim\mathrm{Exp}(1)$ scales all cause-specific hazards of a subject \citep{vaupel1979impact}. Integrating $Z$ out gives $S(t\mid x)=1/(1+\Lambda(t\mid x))$, with $\Lambda=\sum_k\Lambda_k$, a proportional-odds law for the time to first event \citep{bennett1983analysis}. Observed hazard ratios shrink towards one over time, and the causes are dependent given $x$.

The hazards are piecewise constant on 42 log-time segments. On a segment $[a,b]$ the CIF increment is exact,
\begin{equation}
F_k(b\mid x)-F_k(a\mid x)=\frac{\lambda_k}{\sum_j\lambda_j}\,\big[S(a\mid x)-S(b\mid x)\big],
\label{eq:increment}
\end{equation}
for any survival function $S$, so sampling $(T,J)$ and evaluating the joint law are both exact.
Features come from a random network or a Gaussian factor model with numeric, binary and categorical columns. Censoring combines administrative and covariate-dependent random censoring and is calibrated on a pilot sample, never on the rows of the task. Event and censoring times are independent given the observed covariates. \cref{app:method} gives the hyperprior and further details.

\subsection{Exact Joint Targets}
\label{sec:targets}

\cref{eq:increment} gives the exact probability $m(c\mid x^\ast)$ of every cell for every query row. We train with
\begin{equation}
\mathcal{L}(\theta)=-\E\Big[\frac{1}{n_q}\sum_{i,c}m(c\mid x_i^\ast)\log q_\theta(c\mid x_i^\ast,\D)\Big],
\end{equation}
where the expectation is over tasks and $i$ runs over the $n_q$ query rows.
The minimizer is the same as with sampled one-hot labels, but the label noise is removed. In our runs the per-task gradient variance fell by a factor of 1.75.
The target is a joint object: it contains the split of probability between the causes at every time.

\subsection{Architecture, Training and Inference}
\label{sec:arch}

The backbone follows TabPFN~v2 \citep{hollmann2025tabpfnv2}: every feature value is a token, every row has one label token that embeds the observed time and the status, and 12 layers alternate attention over the features of a row, attention over the context rows, and an MLP. Query rows attend to context rows only. The width is 384 with 8 heads; the model has 30.4M parameters and 40 feature slots.
The logit of a cell is $r_{k,b}+\tfrac12 u_k+\tfrac12 v_b$ with a free term and cause and time main effects.
We train from random initialization on 600{,}000 synthetic tasks (8 tasks per update, 75{,}000 updates, AdamW, peak learning rate $10^{-4}$ with warm-up and cosine decay, gradient clipping at 1). Context sizes are log-uniform between 50 and 2{,}048 rows. Training takes about 20 hours on two A100 GPUs. No real data are used for training.

\begin{table*}[t]
\caption{Development benchmark, 22 datasets. IBS, iACE and GCE are multiplied by 100. ``Rank'' is the mean rank on IBS over datasets. ``Wins'' is the number of datasets on which \crpfn{} is better than the row method on IBS / on the C-index / on both. These datasets guided our design choices.}
\label{tab:dev}
\vskip 0.1in
\centering
\small
\begin{tabular}{lcccccccc}
\toprule
Method & IBS $\downarrow$ & C-index $\uparrow$ & iAUC $\uparrow$ & iACE $\downarrow$ & NLL $\downarrow$ & GCE $\downarrow$ & Rank & Wins \\
\midrule
\crpfn{} (ours) & \textbf{8.98} & \textbf{0.673} & \textbf{0.697} & 2.05 & \textbf{1.647} & 4.14 & \textbf{1.55} & -- \\
Cause-specific Cox & 9.15 & 0.667 & 0.690 & 2.18 & 1.757 & 4.41 & 3.59 & 18 / 16 / 15 \\
Fine--Gray & 9.17 & 0.664 & 0.684 & 2.18 & 1.756 & 4.44 & 4.32 & 19 / 16 / 15 \\
Extra survival trees & 9.16 & 0.652 & 0.670 & 2.17 & 1.896 & 4.61 & 4.50 & 21 / 18 / 18 \\
Gradient boosting & 9.17 & 0.652 & 0.673 & 2.18 & 1.751 & 4.58 & 4.91 & 22 / 18 / 18 \\
Random survival forest & 9.40 & 0.644 & 0.661 & 2.30 & 2.258 & 5.08 & 6.36 & 21 / 19 / 18 \\
Neural Fine--Gray & 9.58 & 0.626 & 0.645 & 3.57 & 1.750 & 5.25 & 6.41 & 20 / 20 / 19 \\
SurvivalPFN per cause & 9.52 & 0.631 & 0.655 & 4.33 & 1.806 & 5.84 & 6.91 & 21 / 20 / 19 \\
DeepHit & 9.64 & 0.640 & 0.665 & 3.69 & 2.091 & 5.85 & 7.64 & 22 / 19 / 19 \\
Aalen--Johansen & 9.82 & 0.500 & 0.500 & \textbf{2.02} & 1.820 & \textbf{2.13} & 8.82 & 22 / 22 / 22 \\
\bottomrule
\end{tabular}
\end{table*}

\begin{table*}[t]
\caption{Held-out benchmark, 12 datasets, 60 folds. IBS, iACE and GCE are multiplied by 100. ``Wins'' counts datasets on which \crpfn{} is better than the row method on IBS / on the C-index. The plain readout uses one context and no inference steps.}
\label{tab:test}
\vskip 0.1in
\centering
\small
\begin{tabular}{lccccccc}
\toprule
Method & IBS $\downarrow$ & C-index $\uparrow$ & iAUC $\uparrow$ & iACE $\downarrow$ & NLL $\downarrow$ & GCE $\downarrow$ & Wins \\
\midrule
\crpfn{} (ours) & \textbf{7.66} & \textbf{0.683} & \textbf{0.713} & 1.39 & \textbf{1.535} & 3.18 & -- \\
\crpfn{}, plain readout & 7.67 & 0.681 & 0.710 & 1.64 & 1.543 & 3.30 & -- \\
Cause-specific Cox, full training fold & 7.91 & 0.670 & 0.693 & 1.54 & 1.584 & 3.31 & 10 / 8 \\
Cause-specific Cox, same 1{,}600 rows & 7.93 & 0.658 & 0.680 & 1.58 & 1.601 & 3.35 & 11 / 11 \\
SurvivalPFN per cause & 7.96 & 0.650 & 0.674 & 3.36 & 1.813 & 4.70 & 12 / 11 \\
Aalen--Johansen & 8.19 & 0.500 & 0.500 & \textbf{1.35} & 1.635 & \textbf{1.40} & 12 / 12 \\
\bottomrule
\end{tabular}
\end{table*}

At inference we use three steps that were fixed on the development datasets. (a) Linear interpolation of the cumulative mass inside a time bin. (b) Context bagging: when the training fold has more rows than the context limit of 1{,}600, the prediction is the mean over four random contexts. (c) One multiplicative factor per cause that aligns the mean predicted CIF of the query rows with the Aalen--Johansen estimate of the training fold, followed by a projection that keeps the simplex constraint. No query outcome is used.

\section{Experiments}
\label{sec:experiments}

\paragraph{Datasets and their roles.}
The \emph{development benchmark} has 22 public competing-risk datasets (35 to 18{,}965 rows, 2 to 6 causes). We used it to choose the prior, the training target and the inference steps.
The \emph{held-out benchmark} has 12 further public datasets (137 to 20{,}108 rows, 2 to 6 causes) that we collected after the recipe was fixed. It was not used for any choice. \cref{app:data} lists all datasets, \cref{app:numbers} gives the IBS and the C-index of every method on each of them, and \cref{app:looks} records every evaluation that we ran on the held-out benchmark.

\paragraph{Protocol.}
We use five-fold cross-validation, stratified by status. \crpfn{} receives at most 1{,}600 randomly chosen training rows as context.
Metrics are computed on 41 time points per fold: the integrated Brier score for the CIF with inverse-probability-of-censoring weights \citep[IBS;][]{graf1999assessment}, the competing-risk C-index \citep{wolbers2014concordance}, the integrated time-dependent AUC (iAUC), an integrated calibration-in-the-large error (iACE), a censored negative log-likelihood (NLL), and a grouped calibration error (GCE). Each metric is averaged over causes, then over folds, then over datasets with equal weight.

\paragraph{Baselines.}
Fitted on the full training fold: cause-specific Cox regression with a small ridge penalty, Fine--Gray, cause-specific gradient boosting, extra survival trees and random survival forests, DeepHit, Neural Fine--Gray, and the covariate-free Aalen--Johansen estimator.
We also compare with single-event survival PFNs. We take the released SurvivalPFN checkpoint \citep{qi2026survivalpfn} (18.8M parameters) without modification and apply it once per cause: for cause $k$, events of cause $k$ are the event and all other outcomes are censoring. The $K$ predicted survival curves are combined into CIFs by exact integration of $S\,d\Lambda_k$, with $S$ the product of the $K$ curves. SurvivalPFN receives the same context rows as \crpfn{}. We call this baseline \emph{SurvivalPFN per cause}.

\subsection{Comparison with Per-Dataset Methods}
\label{sec:main}

\paragraph{Development benchmark.}
\crpfn{} has the best mean IBS, C-index, iAUC and NLL (\cref{tab:dev}). Against Cox, the strongest baseline, the IBS difference is $-0.0016$ (paired $t$-test over datasets $p=0.006$; better on 18 of 22 datasets) and the C-index difference is $+0.006$ ($p=0.054$; better on 16 of 22). It is better than Cox on both metrics at once on 15 datasets and worse on both on 3.
These datasets guided our design choices, so \cref{tab:dev} is an optimistic estimate for \crpfn{}. The held-out benchmark is the unbiased one.

\paragraph{Held-out benchmark.}
\crpfn{} lowers the IBS of Cox by 3.2\% and is better on 10 of 12 datasets (\cref{tab:test}). The paired $t$-test over datasets gives $p=0.068$ and the signed-rank test $p=0.005$; the mean is dominated by three small datasets, so we report both.
The C-index is higher by 0.013 (better on 8 of 12, $p=0.12$). \crpfn{} is better than Cox on both metrics on 8 datasets and worse on both on 2.
When Cox is fitted on the same 1{,}600 rows that \crpfn{} sees, \crpfn{} is better on both metrics on 11 of 12 datasets (C-index $+0.025$, $p=0.019$).

\begin{table*}[t]
\caption{\crpfn{} against the single-event SurvivalPFN applied once per cause, same context rows. IBS, iACE and GCE are multiplied by 100. ``Wins'' is the number of datasets on which \crpfn{} is better; $p$ is from a paired $t$-test over datasets.}
\label{tab:spfn}
\vskip 0.1in
\centering
\small
\begin{tabular}{lcccccccc}
\toprule
 & \multicolumn{4}{c}{Development (22 datasets)} & \multicolumn{4}{c}{Held-out (12 datasets)} \\
\cmidrule(lr){2-5}\cmidrule(lr){6-9}
Metric & SurvivalPFN & \crpfn{} & Wins & $p$ & SurvivalPFN & \crpfn{} & Wins & $p$ \\
\midrule
IBS $\downarrow$ & 9.52 & \textbf{8.98} & 21 & 0.005 & 7.96 & \textbf{7.66} & 12 & 0.001 \\
C-index $\uparrow$ & 0.631 & \textbf{0.673} & 20 & $<$0.001 & 0.650 & \textbf{0.683} & 11 & 0.009 \\
iAUC $\uparrow$ & 0.655 & \textbf{0.697} & 20 & 0.001 & 0.674 & \textbf{0.713} & 11 & 0.008 \\
iACE $\downarrow$ & 4.33 & \textbf{2.05} & 22 & 0.001 & 3.36 & \textbf{1.39} & 12 & 0.003 \\
NLL $\downarrow$ & 1.806 & \textbf{1.647} & 22 & 0.032 & 1.813 & \textbf{1.535} & 12 & 0.041 \\
GCE $\downarrow$ & 5.84 & \textbf{4.14} & 20 & 0.001 & 4.70 & \textbf{3.18} & 12 & 0.003 \\
\midrule
IBS and C-index together & \multicolumn{4}{c}{better on 19, worse on 0} & \multicolumn{4}{c}{better on 11, worse on 0} \\
\bottomrule
\end{tabular}
\end{table*}

\begin{figure}[t]
\centering
\includegraphics[width=\columnwidth]{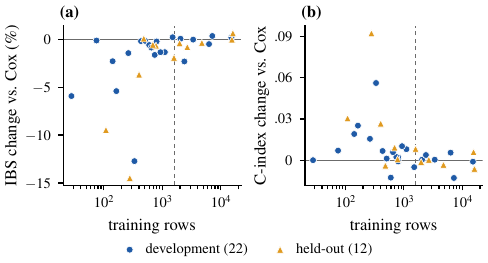}
\caption{\crpfn{} against cause-specific Cox on each of the 34 datasets: (a) relative change in IBS (below zero, \crpfn{} is better), (b) change in C-index (above zero, \crpfn{} is better). Dashed line: context limit of \crpfn{}. Cox always uses all rows.}
\label{fig:perdataset}
\end{figure}

\paragraph{Where the gain over Cox is.}
\cref{fig:perdataset} shows every dataset of both benchmarks.
Below the context limit (23 datasets) \crpfn{} lowers the IBS of Cox by 2.8\% on average, is better on IBS on 21 datasets and better on both metrics on 18.
Above the limit (11 datasets) the two methods are equal: the IBS difference is $-0.3\%$ and the C-index difference is $-0.001$.
Here Cox uses up to ten times more rows than \crpfn{} can read.
Context bagging already matters in this regime: on the five large held-out datasets it moves the C-index difference to Cox from $-0.007$ to $-0.001$ (\cref{app:size_cox}).

\paragraph{Synthetic tasks with known truth.}
We drew 900 new synthetic tasks; the exact CIF is known for 864 of them. The tasks come from six generator families: the training family (PO), four variants that the model never saw (strict proportional hazards, PH; random frailty variance, GF; hidden covariates, HID; an unstructured random-network hazard, MLP), and an older mixture of six named generators (CMIX).
On the 862 tasks where Cox converged, the IBS of \crpfn{} is 6.5\% lower than that of Cox and the C-index is 0.010 higher; the advantage is similar in all six families (IBS difference $-0.0053$ to $-0.0070$; \cref{app:synthetic}). The mean squared error to the true CIF is $3.3\times10^{-3}$ for \crpfn{} and $8.7\times10^{-3}$ for Cox.

\subsection{Single-Event PFNs Applied per Cause}
\label{sec:spfn}

\cref{tab:spfn} compares the two in-context models on all six metrics.
On the held-out benchmark \crpfn{} has the lower IBS than SurvivalPFN per cause on 12 of 12 datasets (mean difference $-3.8\%$, $p=0.001$) and the higher C-index on 11 of 12 ($+0.034$, $p=0.009$).
The largest relative differences are in calibration: the iACE and the GCE of SurvivalPFN per cause are 2.4 and 1.5 times those of \crpfn{}.
The pattern is the same on the development benchmark, and it does not depend on the inference steps: the plain readout of \crpfn{} is also better on IBS on 12 of 12 held-out datasets and on the C-index on 11.
SurvivalPFN per cause is not better than Cox on either benchmark (IBS $+4.0\%$ on development and $+0.6\%$ on held-out data; C-index $-0.036$ and $-0.020$).

\begin{figure*}[t]
\centering
\includegraphics[width=\textwidth]{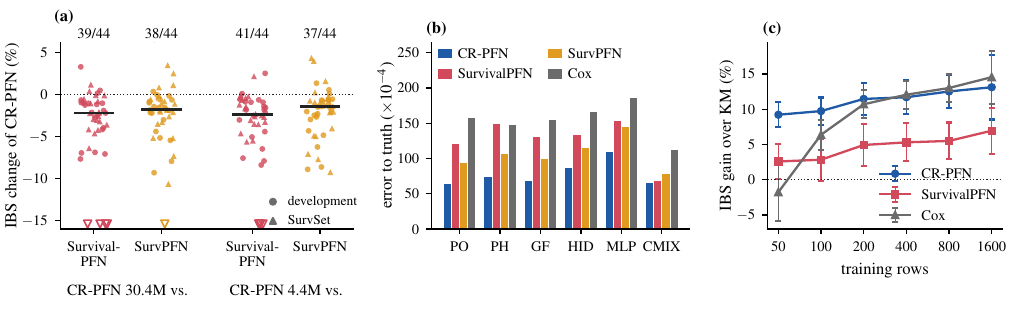}
\caption{Single-event survival (first event of any cause); all models receive the same input.
(a) IBS of \crpfn{} (30.4M and 4.4M parameters) relative to SurvivalPFN and SurvPFN on 44 datasets; below zero, \crpfn{} is better. Bars: medians. Numbers: datasets on which \crpfn{} is better. Open triangles: values below $-15\%$.
(b) Mean squared error to the true survival curve on 861 synthetic tasks, by generator family; PO is the family of the \crpfn{} prior, and CMIX is an older generator outside it.
(c) IBS improvement over Kaplan--Meier (KM) against the number of training rows given to every method (mean $\pm$ s.e.\ over 11 datasets; 6 datasets at 1{,}600 rows).}
\label{fig:single}
\end{figure*}

SurvPFN \citep{boehm2026survpfn}, applied per cause in the same way, gives the same picture (\cref{tab:survpfn}): \crpfn{} has the lower IBS on 22 of 22 development and on 12 of 12 held-out datasets (held-out mean difference $-4.1\%$, $p=0.013$; C-index $+0.030$, $p=0.019$, higher on 9 of 12).

Two facts should be kept in mind. The released SurvivalPFN checkpoint was selected by its authors on real validation datasets that include three of our held-out datasets, which can only favor it. And the comparison is between complete systems: it does not separate the effect of the joint formulation from the effects of prior, backbone and training budget. \cref{sec:single,sec:why} separate part of these effects.

\subsection{Single-Event Survival: the Task of the Single-Event PFNs}
\label{sec:single}

The comparison of \cref{sec:spfn} could favor \crpfn{}, because a single-event model has to be composed cause by cause.
We therefore also compare the in-context models on the task that SurvivalPFN (18.8M parameters) and SurvPFN (4.5M parameters) were built for.
The endpoint is the first event of any cause, so every competing-risk dataset becomes a right-censored single-event dataset.
All models receive exactly the same input: the same context rows, the same times and the same event indicator.
SurvivalPFN and SurvPFN are run once, natively, with their released checkpoints and default settings.
\crpfn{} receives the merged labels as one cause. This is outside its training range of two to six causes, which can only hurt it (\cref{app:conservative}).
We use the plain single-context readout of \crpfn{}.

\begin{table}[t]
\caption{Single-event survival on 44 datasets: 22 development datasets and the 22 SurvSet datasets of the SurvPFN evaluation. All models receive the same input. IBS and iACE are multiplied by 100. ``Wins'' counts datasets on which \crpfn{} (30.4M) is better than the row method on IBS / on the C-index.}
\label{tab:single}
\vskip 0.1in
\centering
\footnotesize
\setlength{\tabcolsep}{2.9pt}
\begin{tabular}{lrcccc}
\toprule
Method & Param. & IBS $\downarrow$ & C $\uparrow$ & iACE $\downarrow$ & Wins \\
\midrule
\crpfn{} (ours) & 30.4M & \textbf{15.38} & \textbf{0.674} & 4.56 & -- \\
\crpfn{}, small (ours) & 4.4M & 15.39 & \textbf{0.674} & 4.20 & 23 / 29 \\
SurvPFN & 4.5M & 15.70 & 0.669 & 4.82 & 38 / 31 \\
SurvivalPFN & 18.8M & 16.03 & 0.654 & 4.91 & 39 / 40 \\
Cox & -- & 15.60 & 0.667 & \textbf{3.74} & 24 / 28 \\
Kaplan--Meier & -- & 17.76 & 0.500 & 3.90 & 39 / 43 \\
\bottomrule
\end{tabular}
\end{table}

\paragraph{Real data.}
\cref{tab:single} pools two groups of 22 datasets: the development benchmark with the any-event endpoint, and the 22 SurvSet datasets \citep{drysdale2022survset} on which SurvPFN was evaluated (five-fold cross-validation, the same preprocessing and no tuning for any method).
\crpfn{} has a lower IBS than SurvivalPFN on 39 of 44 datasets ($-4.0\%$, signed-rank $p<0.001$) and than SurvPFN on 38 ($-2.1\%$, $p<0.001$), and a higher C-index on 40 and 31 ($+0.020$ and $+0.006$; $p<0.001$ and $p=0.004$; \cref{fig:single}a).
The two groups agree: the IBS is lower than for SurvivalPFN and SurvPFN on 19 and 20 of the 22 development datasets, and on 20 and 18 of the 22 SurvSet datasets (\cref{app:groups,app:perdataset}).
SurvivalPFN used five of the SurvSet datasets for checkpoint selection, and four are the same cohorts as development datasets of \crpfn{}. Without these nine, \crpfn{} has the lower IBS than each of the two models on 11 of 13 datasets.

Neither single-event PFN has a lower mean IBS than Cox on its own task ($+2.8\%$ and $+0.6\%$), whereas \crpfn{} is 1.4\% better (24 of 44, $p=0.06$; C-index $+0.008$, $p=0.003$), mostly on the small SurvSet cohorts.
The gain is in discrimination and overall error. The calibration in the large of the plain readout is similar to that of the single-event PFNs and worse than that of Cox; with the inference steps of \cref{sec:arch}, the iACE of \crpfn{} on the development datasets is 38\% and 36\% lower than that of SurvivalPFN and SurvPFN.

\paragraph{Known truth.}
On the synthetic tasks of \cref{sec:main} the mean squared error to the true survival curve is 39\% lower for \crpfn{} than for SurvivalPFN (lower on 690 of 861 tasks) and 27\% lower than for SurvPFN (650 of 861; \cref{fig:single}b).
Five of the six families share the table and censoring recipe of our prior. On the family that does not (CMIX), \crpfn{} and SurvivalPFN are equal (error $-4\%$, lower on 50 of 114 tasks), and \crpfn{} is better than SurvPFN ($-15\%$, 68 of 114).

\paragraph{Training-set size.}
On the 11 development datasets with at least 800 training rows, every method received the same random subset of rows (\cref{fig:single}c).
\crpfn{} has a lower IBS than SurvivalPFN at every size from 50 to 1{,}600 rows (on at least 9 of 11 datasets up to 800 rows, and on 6 of 6 at 1{,}600 rows) and a higher C-index on every dataset.
With 50 rows it lowers the IBS of Cox by 8.7\% (10 of 11 datasets); from 200 rows on the two are close (IBS difference $-0.7\%$ to $+1.7\%$, not significant; \cref{app:curve}).

\subsection{Why Is \crpfn{} Better?}
\label{sec:why}

\begin{figure}[t]
\centering
\includegraphics[width=\columnwidth]{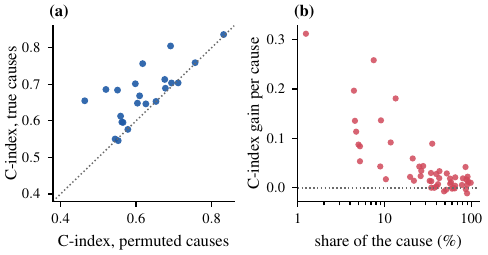}
\caption{(a) Competing-risk C-index of \crpfn{} with permuted and with true cause labels in the context, 22 development datasets; above the line, the true labels are better. (b) C-index of \crpfn{} minus SurvivalPFN per cause for each of the 52 causes, against the share of the cause among all events.}
\label{fig:why}
\end{figure}

\paragraph{\crpfn{} uses the causes.}
We permuted the cause labels among the events of each training fold (three permutations; times, event indicator and the number of events per cause unchanged).
The competing-risk predictions of \crpfn{} get worse on 21 of 22 development datasets in IBS and on 19 in C-index (mean $-0.052$; \cref{fig:why}a), and the per-cause error to the true CIFs on synthetic tasks doubles ($+114\%$, worse on 774 of 864 tasks).
\crpfn{} therefore reads the cause-specific information in the context, not only the overall event process (\cref{app:perm}).

\paragraph{Where the joint model helps.}
The advantage over Cox shrinks with the number of training rows on the development benchmark (Spearman $\rho=0.56$, $p=0.007$), as expected for a model whose prior matters most when data are few.
Against SurvivalPFN per cause, the gain in discrimination is concentrated on rare causes (52 causes, $\rho=-0.71$, $p<10^{-8}$; \cref{fig:why}b): for causes below the median share of events the C-index is higher by 0.081, above it by 0.011.
A single-event model applied to a rare cause sees few events and treats all others as censored; a joint model whose prior shares covariate effects and baselines between causes can borrow strength from the frequent causes. This explanation is a hypothesis; the finding is exploratory.
We had expected the gain to grow with the strength of competition between causes; it did not ($\rho=0.22$, $p=0.33$; \cref{app:hypotheses}).

\paragraph{The prior.}
To separate the prior from the rest of the model, we evaluated the checkpoints of the ablation study (\cref{sec:ablation}; same network, initial weights, schedule and number of tasks) on the 44 single-event datasets (\cref{app:priorswap}).
Replacing a mixture of six named generators by our prior, with network and training fixed, lowers the IBS by 1.6\% (better on 33 of 44 datasets, $p=0.002$), mainly through calibration (iACE$\times100$ from 6.1 to 4.3), and raises the C-index by 0.002.
With the mixture prior the \crpfn{} network already ranks patients better than SurvivalPFN (C-index $+0.015$, 33 of 44, $p<0.001$) and is at the level of SurvPFN.
Of the final gap to SurvivalPFN, the prior accounts for 39\% in IBS but only 9\% in C-index; most of the ranking advantage comes from the rest of the model (\cref{tab:decomp}).

\begin{figure}[t]
\centering
\includegraphics[width=\columnwidth]{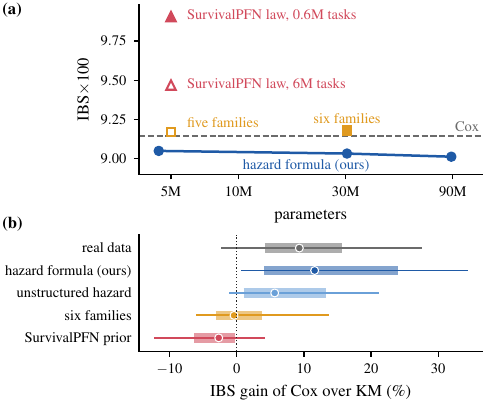}
\caption{(a) Development IBS against model size, by training prior (single-context readout). Squares: mixtures of five (open) or six (filled) generators, most of them hazard-based. The two triangles are the same network after 0.6M and 6M tasks. (b) How much Cox improves the IBS over Kaplan--Meier (KM) on 44 real datasets and on about 250 tasks from each prior (dot: median; bar: quartiles; line: 10 to 90\%).}
\label{fig:priorsize}
\end{figure}

\paragraph{Why this prior is stronger.}
That our prior is one formula is not the reason: the event law of SurvivalPFN is also one formula. A 5.0M-parameter network trained on it, extended to $K$ causes, has an 8.0\% higher development IBS than the same network trained on a mixture of hazard laws (worse on 21 of 22 datasets), and ten times more tasks do not close the gap (\cref{fig:priorsize}a).
Of the seven one-formula priors that we compared with such a mixture, three were worse and two equal; only the prior of \cref{sec:prior} and its unstructured variant were better (\cref{app:priorevidence}).
What differs is the generated data (\cref{fig:priorsize}b). On real data a simple regression helps: Cox has a lower IBS than Kaplan--Meier on 39 of 44 datasets (median gain 9.3\%). The same holds for 92\% of the tasks from our prior (median 11.6\%), but for only 47\% from the six-family mixture and 21\% from the prior of SurvivalPFN.
Our prior also transfers better: on tasks from two priors that neither model has seen, the error is 26 to 30\% below that of the mixture-trained model.
And real data are more probable under it: the prequential likelihood is higher on 35 of 43 datasets ($p<0.001$).

\paragraph{Is the task too simple for a large model?}
We trained a 4.4M-parameter \crpfn{} (SurvPFN has 4.5M) from scratch with the recipe of the main model.
On the 44 single-event datasets it is better than SurvPFN (IBS $-2.0\%$, 37 of 44, $p<0.001$) and SurvivalPFN (IBS $-4.0\%$, 41 of 44), and not worse than the 30.4M model ($+0.1\%$, $p=0.98$).
But the task is not simple: with the event law of SurvivalPFN, a network of this size stays 3.5\% above the IBS of Cox after 6M tasks; with our prior it is 1.1\% below after 0.6M.
With our prior, little IBS is left to gain. On synthetic tasks shaped like the 22 development datasets, the IBS$\times100$ is 11.42 without covariates, 10.27, 10.25 and 10.22 for the 4.4M, 30.4M and 88.6M models, and 10.00 for the true CIF. The small model already removes 81\% of the error that can be removed.
Larger models are still closer to the true CIF: against the 30.4M model, the squared error is 11\% higher for the 4.4M model and 10\% lower for the 88.6M model, and the gain of the largest model grows with the context, from 3\% below 150 rows to 22\% above 2{,}048. Each step in size changes the IBS by only 0.2 to 0.5\%, which outcome noise hides on real data (\cref{app:size}).

\subsection{Ablations on the Development Benchmark}
\label{sec:ablation}

\begin{table}[t]
\caption{Ablations on the development benchmark (single-context readout, 600{,}000 tasks unless noted). IBS is multiplied by 100. ``Both'' counts datasets (of 22) where the row is better than Cox on IBS and C-index.}
\label{tab:ablation}
\vskip 0.1in
\centering
\footnotesize
\setlength{\tabcolsep}{4pt}
\begin{tabular}{lccc}
\toprule
Variant & IBS $\downarrow$ & C $\uparrow$ & Both \\
\midrule
Mixture prior, fixed context & 9.18 & 0.651 & 3 \\
Hazard prior (Eq.~\ref{eq:hazard}), fixed context & 9.10 & 0.670 & 9 \\
\quad + variable context & 9.07 & 0.666 & 10 \\
\quad + exact joint targets & 9.05 & 0.672 & 11 \\
\quad + shared frailty & 9.03 & 0.670 & 10 \\
\quad + exact targets + frailty & 9.03 & 0.672 & 13 \\
\quad\quad + inference steps (full) & \textbf{8.98} & \textbf{0.673} & \textbf{15} \\
\midrule
Unstructured hazard, 150{,}000 tasks & 9.18 & 0.654 & 1 \\
Hazard prior, 150{,}000 tasks & 9.16 & 0.665 & 6 \\
\bottomrule
\end{tabular}
\end{table}

\cref{tab:ablation} isolates the design choices. All rows use the same architecture, initial weights and schedule. Two seeds of the base recipe differ by 0.005 in IBS$\times100$ and by 0.003 in the C-index.
The prior is the largest factor: replacing the mixture of six named generator families by the prior of \cref{sec:prior}, with the context size held fixed, improves the C-index by 0.018 ($p=0.007$) and the IBS by 0.0008 ($p=0.010$).
Structure in the hazard matters: a prior whose log-hazard is one unstructured random network of $(x,\log t)$, with almost no similarity between causes, is 0.011 worse in C-index at equal training ($p=0.024$).
Exact joint targets and the shared frailty each help, and their gains add.

Size has a much smaller effect. The 4.4M-parameter model is 0.2\% worse in IBS than the 30.4M model. An 88.6M-parameter model, trained with a widened prior on up to 6M tasks, is 0.2\% better (15 of 22 datasets), and equal on the held-out benchmark (\cref{app:looks}).

\section{Discussion}
\label{sec:discussion}

\paragraph{The difference from single-event survival PFNs.}
SurvivalPFN and the other survival PFNs predict the law of one event time. \crpfn{} predicts the joint law of time and cause. This has three consequences.
First, a single-event model that receives cause $k$ as the event and the other causes as censoring targets $G_k(t\mid x)=1-\exp\{-\Lambda_k(t\mid x)\}$, the risk of cause $k$ in a population where the other causes do not exist. This is not the CIF: $G_k\ge F_k$, and $\sum_kG_k+S\ge1$ (\cref{app:estimand}). On our 34 datasets the nonparametric estimates of $\sum_kG_k+S$ are above one in every dataset, with a median of 1.056 and a maximum of 1.43. The single-event outputs have to be composed, as we did in \cref{sec:spfn}; a joint output needs no composition and is coherent for every query row.
Second, the composition of $K$ separately inferred posterior predictive distributions is not the posterior predictive distribution of the CIF, because the CIF is a non-linear functional of all hazards. It also needs $K$ forward passes.
Third, a single-event prior has no place for the relation between causes. The events that a single-event model sees as censoring share covariate effects, baseline shape and unobserved frailty with the event of interest. The prior of \cref{sec:prior} encodes these regularities, and the ablation with an unstructured hazard shows that they matter.

On the single-event task the joint output plays no role, yet \crpfn{} is still better than both single-event PFNs, at the same input and at the same model size. What our experiments do not isolate is the joint output itself: that would need a single-event model trained with our backbone, prior family and budget (\cref{app:discussion}).

\paragraph{Limitations.}
\crpfn{} reads at most 1{,}600 context rows and 40 feature columns. On larger datasets it matches Cox but does not beat it; one held-out dataset with 45 encoded columns could not be scored.
The held-out advantage over Cox in mean IBS is not significant at the 5\% level with a paired $t$-test, and three small datasets carry most of it; the per-dataset win counts are the more robust summary.
The Cox baseline uses a fixed penalty. A Cox model with a tuned penalty was slightly better than the fixed one on the 20 development datasets where we ran it.
All ablation arms and the 4.4M-parameter model have one seed; the base prior has two.
The six-family mixture and our prior also differ in features and censoring.
The size comparison with SurvPFN controls the number of parameters, not the architecture.
We did not test other output heads, such as a discrete-hazard head, which may treat very rare causes better. Calibration in the large still depends on a post-hoc factor.
We did not study time-varying covariates, left truncation or interval censoring.

\section{Conclusion}

\crpfn{} brings in-context learning to competing risks. A prior over joint hazard models, an output that places time and cause on one simplex, and exact training targets let a transformer trained only on synthetic tasks predict coherent cumulative incidence functions for a new dataset in one forward pass.
On real data it is better than the standard per-dataset estimators when the cohort is small, equal to them when it is large, and better than single-event survival PFNs, both when they are applied cause by cause and on their own single-event task.
The prior has a much larger effect than the number of parameters.
The next steps are longer contexts for large cohorts and a single-event model trained with our prior and backbone, which would isolate the effect of the joint output.

\bibliography{crpfn}
\bibliographystyle{icml2027}

\newpage
\appendix
\onecolumn

\section{Datasets}
\label{app:data}

\cref{tab:data} lists the 34 datasets. ``Mass'' is the total probability of the single-event marginals of \cref{app:estimand}; ``Over'' is the mean relative overstatement of the cause-specific risk in percent.

\begin{table}[h]
\caption{Datasets. $n$: rows; $K$: causes; Ev.: fraction of rows with an observed event.}
\label{tab:data}
\vskip 0.1in
\centering
\footnotesize
\begin{tabular}{lrrrrr@{\hskip 2.5em}lrrrrr}
\toprule
\multicolumn{6}{c}{Development benchmark} & \multicolumn{6}{c}{Development (continued) and held-out benchmark} \\
Dataset & $n$ & $K$ & Ev. & Mass & Over & Dataset & $n$ & $K$ & Ev. & Mass & Over \\
\midrule
aidssi & 329 & 2 & 0.67 & 1.19 & 28 & rotterdam & 2982 & 2 & 0.56 & 1.03 & 26 \\
bmj\_focus & 1000 & 2 & 0.34 & 1.03 & 9 & sir\_adm & 747 & 2 & 0.98 & 1.18 & 82 \\
bmj\_ncr & 1000 & 2 & 0.29 & 1.02 & 7 & trace & 1878 & 2 & 0.52 & 1.00 & 8 \\
bmt & 35 & 2 & 0.69 & 1.15 & 23 & transplant & 815 & 3 & 0.91 & 1.17 & 69 \\
bmtcrr & 177 & 2 & 0.74 & 1.17 & 27 & wihs & 1164 & 2 & 0.89 & 1.29 & 39 \\
cgvhd & 100 & 3 & 0.96 & 1.11 & 25 & \multicolumn{6}{l}{\emph{Held-out benchmark}} \\
colon & 929 & 2 & 0.54 & 1.02 & 24 & ist & 19433 & 6 & 0.22 & 1.02 & 10 \\
ebmt2 & 8966 & 6 & 0.37 & 1.06 & 16 & crash2 & 20108 & 5 & 0.15 & 1.01 & 7 \\
flchain & 7874 & 3 & 0.28 & 1.03 & 10 & divat1 & 5943 & 3 & 0.37 & 1.05 & 25 \\
follic & 541 & 2 & 0.64 & 1.11 & 36 & unempdur & 3343 & 3 & 0.59 & 1.20 & 34 \\
four\_d & 636 & 2 & 0.58 & 1.12 & 23 & thoro & 2470 & 6 & 0.80 & 1.43 & 60 \\
framingham & 4215 & 2 & 0.41 & 1.04 & 12 & metabric & 1980 & 2 & 0.58 & 1.14 & 25 \\
melanoma & 205 & 2 & 0.35 & 1.02 & 9 & diabetes\_cx & 978 & 2 & 0.37 & 1.02 & 12 \\
mgus2 & 1384 & 2 & 0.70 & 1.08 & 36 & hd & 865 & 2 & 0.49 & 1.06 & 23 \\
nhanes & 18965 & 3 & 0.27 & 1.02 & 9 & epileptic & 605 & 2 & 0.35 & 1.05 & 11 \\
paquid & 2561 & 2 & 0.42 & 1.07 & 16 & prostate\_byar & 502 & 3 & 0.71 & 1.21 & 34 \\
pbc & 418 & 2 & 0.45 & 1.05 & 22 & pbc3 & 349 & 2 & 0.26 & 1.03 & 10 \\
 & & & & & & bmt\_copelan & 137 & 2 & 0.61 & 1.10 & 19 \\
\bottomrule
\end{tabular}
\end{table}

\section{Use of the Held-Out Benchmark}
\label{app:looks}

The held-out benchmark was assembled after the training recipe and the checkpoint were fixed. Sixteen datasets were collected. One has 45 encoded columns and cannot be read by the model. Three have at most three encoded covariates and are reported separately below. The remaining 12 form the held-out benchmark.
We evaluated \crpfn{} on it three times, always with the same checkpoint and with rules written down before scoring.
\begin{enumerate}
\item[(1)] The single-context readout: IBS difference to Cox $-0.0024$ ($-3.0\%$, better on 8 of 12), C-index $+0.011$ (better on 7 of 12).
\item[(2)] The mean of three models (exact targets with frailty, exact targets without frailty, sampled targets with frailty), chosen on the development benchmark: IBS difference to Cox $-0.0026$, C-index $+0.010$; the difference to the single model is within noise.
\item[(3)] The inference steps of \cref{sec:arch}, which had been fixed on the development benchmark before the held-out benchmark existed. This is the result in \cref{tab:test}.
\end{enumerate}
No choice was made on the held-out benchmark. We report (3) as the main result because it is the inference procedure that was selected on development data, and we give (1) in \cref{tab:test} for comparison.

The Cox solver did not converge within its iteration limit on 5 of 60 training folds. We refitted those folds with a larger limit and the same objective. Without the refitted folds (55 folds) the conclusions are the same: IBS difference $-0.0024$ (better on 10 of 12), C-index $+0.013$ (better on 8 of 12).
On the three datasets with at most three covariates, \crpfn{} has the lower IBS on all three (mean difference $-0.0007$) and a C-index equal to that of Cox ($-0.001$). One of them has only seven distinct predicted curves among 200 test rows, which makes its C-index unstable.

After these evaluations we scored the two single-event baselines, once each.
\begin{enumerate}
\item[(4)] SurvivalPFN per cause, with the adapter and the checkpoint that we had used on the development benchmark. All 60 folds ran. SurvivalPFN accepts up to 99 columns and can read the dataset with 45 encoded columns that \crpfn{} cannot; on it SurvivalPFN per cause has IBS 0.0556 and C-index 0.677, and Cox has 0.0513 and 0.796.
\item[(5)] SurvPFN \citep{boehm2026survpfn} per cause, with its released checkpoint (4.5M parameters), the same context rows and the same composition of cause-specific hazards into cumulative incidences. Its authors document a range of 2 to 10 covariate columns. After encoding, 16 development datasets and 5 held-out datasets are inside this range. We also ran the datasets outside the range, because the architecture accepts any number of columns, and we report the two groups separately (\cref{tab:survpfn}). Test patients with identical covariates receive the mean of their predictions, which removes floating-point differences of about $10^{-7}$ that otherwise change rank-based metrics on datasets with few distinct covariate rows.
\end{enumerate}
\crpfn{} has the lower IBS on every dataset of every group of \cref{tab:survpfn}. SurvPFN per cause is not better than Cox (IBS $+4.1\%$ on development and $+0.9\%$ on held-out data; C-index $-0.027$ and $-0.016$), and on the held-out benchmark it is close to SurvivalPFN per cause (IBS$\times100$ 7.99 against 7.96; C-index 0.654 against 0.650).

\begin{table}[!htb]
\caption{\crpfn{} against SurvPFN \citep{boehm2026survpfn} applied once per cause. ``In range'' are the datasets with 2 to 10 encoded covariate columns, the range documented for SurvPFN. Each cell gives SurvPFN per cause / \crpfn{}; IBS, iACE and GCE are multiplied by 100. ``Wins'' is the number of datasets on which \crpfn{} is better on IBS / C-index / both.}
\label{tab:survpfn}
\vskip 0.1in
\centering
\footnotesize
\setlength{\tabcolsep}{3pt}
\begin{tabular}{lccccccc}
\toprule
Datasets & IBS $\downarrow$ & C-index $\uparrow$ & iAUC $\uparrow$ & iACE $\downarrow$ & NLL $\downarrow$ & GCE $\downarrow$ & Wins \\
\midrule
Dev., all (22) & 9.52 / \textbf{8.98} & 0.640 / \textbf{0.673} & 0.664 / \textbf{0.697} & 4.78 / \textbf{2.05} & 1.772 / \textbf{1.647} & 6.48 / \textbf{4.14} & 22 / 20 / 20 \\
Dev., in range (16) & 9.99 / \textbf{9.42} & 0.618 / \textbf{0.645} & 0.640 / \textbf{0.665} & 4.80 / \textbf{1.87} & 1.872 / \textbf{1.730} & 6.59 / \textbf{4.19} & 16 / 15 / 15 \\
Held-out, all (12) & 7.99 / \textbf{7.66} & 0.654 / \textbf{0.683} & 0.682 / \textbf{0.713} & 3.03 / \textbf{1.39} & 1.654 / \textbf{1.535} & 4.83 / \textbf{3.18} & 12 / 9 / 9 \\
Held-out, in range (5) & 8.69 / \textbf{8.50} & 0.608 / \textbf{0.636} & 0.640 / \textbf{0.664} & 2.63 / \textbf{0.96} & 1.894 / \textbf{1.771} & 4.68 / \textbf{3.17} & 5 / 3 / 3 \\
\bottomrule
\end{tabular}
\end{table}

Finally, we trained the 88.6M-parameter model of \cref{sec:ablation} and evaluated it twice, with rules written down before scoring and no choice made from the results.
\begin{enumerate}
\item[(6)] At 2M tasks, the newest checkpoint of the then running training job: with the inference steps it differs from the 30.4M model by $-0.00002$ in IBS (better on 6 of 12) and $-0.002$ in C-index.
\item[(7)] At 5M tasks, the checkpoint chosen on the development benchmark by a fixed rule after training ended: it lowers the IBS of Cox by 3.3\% (better on 11 of 12) and raises the C-index by 0.014; against the 30.4M model the IBS differs by $-0.0001$ ($-0.1\%$, better on 8 of 12, $p=0.44$) and the C-index by $+0.0003$.
\end{enumerate}
In total the held-out benchmark was used seven times: three evaluations of the paper model, one for each single-event baseline and two for the 88.6M model. The single-event analyses of \cref{sec:single,sec:why,app:single,app:why} do not use it.

\section{Method Details}
\label{app:method}

\subsection{Quantities That the Joint Output Gives}
\label{app:quantities}

The vector $q_\theta(\cdot\mid x^\ast,\D)$ of \cref{sec:output} contains more than the CIFs. Three quantities follow from it by simple sums, for every query row and without another forward pass:
\begin{itemize}
\item the probability that the first event is of cause $k$ (before the last bin), $\hat P(J=k\mid x^\ast)=\sum_b q_\theta(k,b\mid x^\ast,\D)$;
\item the cause distribution given an event in time bin $b$, $\hat P(J=k\mid T\in b,x^\ast)=q_\theta(k,b\mid x^\ast,\D)\,/\sum_j q_\theta(j,b\mid x^\ast,\D)$;
\item the expected time lost to cause $k$ before a horizon $t_0$, $\int_0^{t_0}\hat F_k(t\mid x^\ast)\,dt$.
\end{itemize}
The output of a single-event model does not contain these quantities, because they need the joint law of time and cause.
The same holds for the training target of \cref{sec:targets}: it contains the split of probability between the causes at every time, which a single-event simulator does not define.

\subsection{Hyperprior}
\label{app:prior}

\cref{tab:hyper} gives the main hyperparameters of the prior. LogU denotes a log-uniform law.

\begin{table}[!htb]
\caption{Main hyperparameters of the synthetic prior.}
\label{tab:hyper}
\vskip 0.1in
\centering
\small
\begin{tabular}{ll}
\toprule
Quantity & Law \\
\midrule
Context rows; query rows & LogU(50, 2048); LogU(32, 512) \\
Number of causes $K$ & 2: 0.60, 3: 0.22, 4: 0.08, 5: 0.05, 6: 0.05 \\
Encoded feature columns & log-uniform on 1 to 40 \\
Share of the rarest cause & $\max\{0.01, K^{-1}e^{-E}\}$, $E\sim\mathrm{Exp}(1)$; other shares Dirichlet \\
Time scale $\tau$ & LogU(0.05, 5000) \\
Signal strength $\sigma$ (log-hazard s.d.) & LogU(0.4, 2.2) \\
Non-linear share $\nu$ & Beta(0.6, 2.4) \\
Non-proportional amplitude $\kappa$ & Beta(0.5, 2.5) \\
Sharing of effects between causes $\rho_c$ & Beta(2, 2) \\
Sharing of baselines between causes $\rho_b$ & U(0, 1) \\
Baseline slope; bump amplitude & N(0, $0.35^2$); half-normal(0.5) \\
Shared frailty & Exp(1) \\
Censoring fraction & U(0.05, 0.85) \\
Administrative share of censoring & Beta(0.5, 1) \\
Feature types & numeric 0.6, binary 0.2, categorical 0.2 (3 to 5 levels) \\
Feature generator & random network 0.8, Gaussian factor model 0.2 \\
Missing feature values & none \\
\bottomrule
\end{tabular}
\end{table}

\subsection{Model Averaging and Reproducibility}
\label{app:repro}

Averaging three models trained with different targets or priors changes the development IBS by about 0.2\%, and averaging over column permutations has no effect. The inference steps of \cref{sec:arch} therefore use neither.

The synthetic prior, the training recipe and the evaluation protocol are described in \cref{sec:model,sec:experiments} and in this appendix. Every synthetic task is a deterministic function of a seed and a task index. All real datasets are public. We will release the code, the checkpoint and the per-fold predictions.

\section{Competing Risks Are Not $K$ Single-Event Problems}
\label{app:estimand}

A natural reaction to competing risks is to apply a single-event PFN once per cause and to treat the other causes as censoring.
This section gives the details behind \cref{sec:discussion}: what changes when the predicted object changes, how large the difference between the two estimands is on real data, and what it costs to compose single-event predictions into CIFs.

\subsection{What Changes with the Predicted Object}
\label{app:compare}

\cref{tab:compare} lists the differences. The rows are consequences of the predicted object, not implementation details.
The published survival PFNs differ from each other in their priors and outputs, but all of them are in the middle column.
\citet{qi2026survivalpfn} describe four priors for SurvivalPFN: direct outputs of random networks, random monotone maps, covariate-dependent mixtures of Weibull or log-normal components, and a mixture of these priors. The released model, which we use, is trained on the random monotone maps alone, with four censoring mechanisms. In their ablation the mixture of priors did not clearly improve on this single prior.
SurvPFN \citep{boehm2026survpfn} draws Weibull event times from structural causal models and trains with a right-censored likelihood.
SurvICL \citep{alberge2026survicl} uses a proportional-odds prior and predicts quantiles of the event time.
SurvPFN lists competing risks as not addressed, and SurvICL names them as an extension.

\begin{table}[!htb]
\caption{Single-event survival PFNs and \crpfn{}. $G_k$ is the single-event marginal of cause $k$ (\cref{app:marginals}).}
\label{tab:compare}
\vskip 0.1in
\centering
\small
\renewcommand{\arraystretch}{1.15}
\begin{tabular}{>{\raggedright\arraybackslash}p{0.22\textwidth}>{\raggedright\arraybackslash}p{0.34\textwidth}>{\raggedright\arraybackslash}p{0.36\textwidth}}
\toprule
 & Single-event survival PFN & \crpfn{} (this work) \\
\midrule
Predicted object & law of one event time $T$ & joint law of time and cause $(T,J)$ \\
Other causes in the context & must be coded as censoring & observed labels that carry information \\
Assumption on the other causes & independent of the event of interest given $x$ & none; dependence between the causes is part of the prior \\
Loss to follow-up & independent of the event given $x$ & independent of the event given $x$ \\
Output for $K$ causes & $K$ forward passes, $K$ separate marginals & one forward pass, one simplex \\
Total probability mass & $\sum_kG_k+S$ is not constrained; above 1 on 34 of 34 datasets (\cref{fig:estimand}) & $\sum_kF_k+S=1$ by construction \\
Prior & one event-time law per task & $K$ hazards with shared effects, shared baselines, rare causes and a shared frailty \\
Simulator defines & the law of one event time & the exact probability of every (cause, time-bin) cell \\
\bottomrule
\end{tabular}
\end{table}

\subsection{Single-Event Marginals and the Cumulative Incidence}
\label{app:marginals}

A single-event model that receives cause $k$ as the event and all other causes as censoring targets $G_k(t\mid x)=1-\exp\{-\Lambda_k(t\mid x)\}$.
This is the probability of cause $k$ in a hypothetical population where the other causes do not exist and the hazard of cause $k$ is unchanged. It is the law of the latent time to cause $k$ when the causes are independent given $x$, and data with competing risks cannot show whether they are \citep{tsiatis1975nonidentifiability}. The CIF needs no such assumption.

\begin{proposition}
\label{prop:gap}
For every $x$, $t$ and $k$, $G_k(t\mid x)\ge F_k(t\mid x)$. The inequality is strict when cause $k$ and at least one other cause have positive hazard before $t$. Hence $\sum_k G_k(t\mid x)+S(t\mid x)\ge 1$.
\end{proposition}
\begin{proof}
$G_k(t)-F_k(t)=\int_0^t \big(e^{-\Lambda_k(u)}-S(u)\big)\lambda_k(u)\,du$ and $S(u)=e^{-\Lambda_k(u)}\prod_{j\neq k}e^{-\Lambda_j(u)}\le e^{-\Lambda_k(u)}$.
\end{proof}

\begin{figure}[!htb]
\centering
\includegraphics[width=\textwidth]{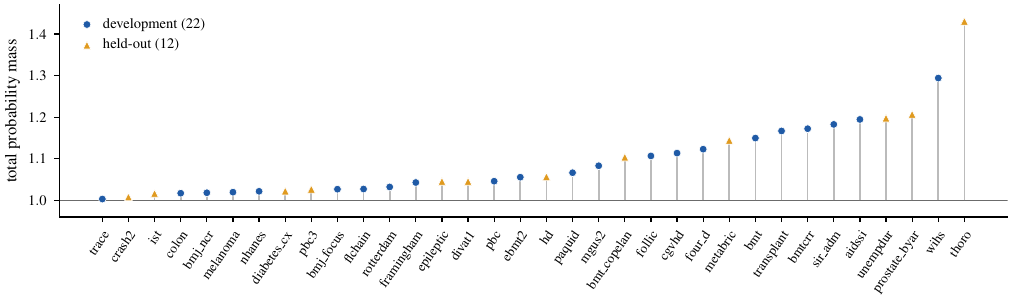}
\caption{Total probability mass when each cause is treated as a single-event problem and the other causes as censoring (nonparametric estimates, 90th percentile of event times). A coherent competing-risk model gives exactly one.}
\label{fig:estimand}
\end{figure}

The statement is classical \citep{gooley1999estimation,andersen2012competing}. Its size on real data is what matters for the design of a foundation model, so we measured it on the 34 datasets without any learned model.
For each dataset we computed the Kaplan--Meier estimate of $G_k$ \citep{kaplan1958nonparametric} with other causes censored, and the Aalen--Johansen estimate of $F_k$, at the 90th percentile of the observed event times.
\cref{fig:estimand} shows the total mass $\sum_k \hat G_k+\hat S$.
It is above one in all 34 datasets. The median is 1.056, 14 datasets are above 1.10, and the largest value is 1.43.
The relative overstatement of the cause-specific risk, averaged over the causes of a dataset, has a median of 23\%; in 19 of 34 datasets at least one cause is overstated by more than 25\%.
The gap is not an estimation error, because the Kaplan--Meier estimate is the nonparametric maximum-likelihood answer to the single-event question. By \cref{prop:gap}, a single-event predictor that is exact for its own target has this gap too.
It is the reason why the single-event baselines of \cref{sec:spfn} compose the $K$ predicted curves instead of reporting $1-\hat S_k$.

\subsection{The Cost of Composing Single-Event Predictions}
\label{app:compose}

A single-event PFN can be repaired after the fact: run it $K$ times, convert each predicted curve to a cumulative hazard, and integrate $S\,d\Lambda_k$. This is our per-cause baseline of \cref{sec:spfn}.
The repair has three costs that the joint formulation removes.

First, it needs $K$ forward passes.

Second, the composition of $K$ separately inferred posterior predictive distributions is not the posterior predictive distribution of the CIF. The CIF is a non-linear functional of all hazards, and the causes are dependent a posteriori.

Third, the prior of a single-event model has no place for the fact that the ``censoring'' events share covariate effects, baseline shape and unobserved frailty with the event of interest. These are the regularities that a competing-risk prior can encode and that the network can use in context. The ablation with an unstructured hazard (\cref{sec:ablation}) shows that they matter.

The larger calibration error of the composed predictions in \cref{tab:spfn,tab:survpfn} is consistent with these points.
The composition does correct the estimand itself. We had expected the per-cause baseline to fall further behind on datasets with stronger competition, and it does not (\cref{app:hypotheses}). This suggests that, with a correct composition, the estimand gap of \cref{fig:estimand} is not what limits the per-cause baseline on these data.

\section{Additional Competing-Risk Results}
\label{app:cr}

\subsection{The Gain over Cox and the Number of Training Rows}
\label{app:size_cox}

\cref{fig:cause}c shows the IBS difference to Cox on the 22 development datasets against the number of training rows. On the 11 smaller datasets \crpfn{} lowers the IBS by 2.9\% on average, on the 11 larger ones by 0.5\%.
Over both benchmarks, the difference is $-2.8\%$ below the context limit (23 datasets) and $-0.3\%$ above it (11 datasets).

Above the limit Cox uses up to ten times more rows than \crpfn{} can read, and context bagging recovers a part of this information.
On the six development datasets above the limit, bagging improves both the IBS and the C-index on all six. On the five held-out datasets above the limit, it moves the C-index difference to Cox from $-0.007$ to $-0.001$.
The four random contexts together still contain only about 35\% of the training rows of the two largest datasets, so a longer context is the natural next step.

\subsection{Synthetic Tasks by Generator Family}
\label{app:synthetic}

\cref{tab:synfamily} gives the comparison of \cref{sec:main} for each of the six generator families.
\crpfn{} has the lower IBS on 75\% of the tasks, and its mean error to the true CIFs is less than half of that of Cox in every family.
The advantage is not limited to the family of the training prior (PO): the IBS difference is between $-0.0053$ and $-0.0070$ in all six families.
The C-index in \cref{tab:synfamily} is averaged over the causes for which it is defined, because a rare cause can have no comparable pair among the 300 test rows of a task.

\begin{table}[!htb]
\caption{Competing-risk synthetic tasks by generator family, for the tasks where Cox converged. IBS is multiplied by 100. ``Error'' is the mean squared error to the true CIF, multiplied by $10^4$; the exact CIF is not available for some CMIX tasks. ``Lower'' is the share of tasks on which \crpfn{} has the lower value.}
\label{tab:synfamily}
\vskip 0.1in
\centering
\footnotesize
\setlength{\tabcolsep}{4.5pt}
\begin{tabular}{lcccccccccc}
\toprule
 & & \multicolumn{3}{c}{IBS $\downarrow$} & \multicolumn{2}{c}{C-index $\uparrow$} & & \multicolumn{3}{c}{Error to the true CIF $\downarrow$} \\
\cmidrule(lr){3-5}\cmidrule(lr){6-7}\cmidrule(lr){9-11}
Family & Tasks & \crpfn{} & Cox & Lower & \crpfn{} & Cox & Tasks & \crpfn{} & Cox & Lower \\
\midrule
PO (training prior) & 145 & \textbf{9.47} & 10.17 & 71\% & \textbf{0.656} & 0.644 & 145 & \textbf{28} & 85 & 74\% \\
PH (proportional hazards) & 140 & \textbf{8.97} & 9.62 & 66\% & \textbf{0.670} & 0.657 & 140 & \textbf{30} & 87 & 69\% \\
GF (random frailty variance) & 141 & \textbf{9.35} & 10.01 & 71\% & \textbf{0.657} & 0.645 & 141 & \textbf{29} & 83 & 72\% \\
HID (hidden covariates) & 145 & \textbf{9.53} & 10.14 & 74\% & \textbf{0.641} & 0.631 & 145 & \textbf{38} & 88 & 72\% \\
MLP (unstructured hazard) & 141 & \textbf{9.13} & 9.82 & 77\% & \textbf{0.673} & 0.666 & 141 & \textbf{48} & 107 & 77\% \\
CMIX (older mixture) & 150 & \textbf{8.28} & 8.82 & 89\% & \textbf{0.598} & 0.591 & 114 & \textbf{21} & 69 & 92\% \\
\midrule
All & 862 & \textbf{9.12} & 9.76 & 75\% & \textbf{0.649} & 0.638 & 826 & \textbf{33} & 87 & 76\% \\
\bottomrule
\end{tabular}
\end{table}

\subsection{Single-Event PFNs Applied per Cause}
\label{app:percause}

\crpfn{} is better than SurvivalPFN per cause on IBS and C-index together on 19 of 22 development and 11 of 12 held-out datasets, and there is no dataset on which it is worse on both.
SurvivalPFN per cause does not reach Cox on either benchmark (\cref{tab:dev,tab:test}): its IBS is 4.0\% higher on development and 0.6\% higher on held-out data, and its C-index is lower by 0.036 and 0.020.
SurvPFN per cause gives the same picture (\cref{app:looks}).

\section{Additional Single-Event Results}
\label{app:single}

\subsection{Results by Dataset Group}
\label{app:groups}

\cref{tab:single} pools two groups of datasets. \cref{tab:groupmeans,tab:grouppairs} give the results for each group, and for the 13 SurvSet datasets that remain after we remove every dataset that SurvivalPFN used for checkpoint selection or that shares its cohort with a development dataset of \crpfn{}.

\paragraph{Development datasets.}
\crpfn{} has a lower IBS than SurvivalPFN on 19 of 22 datasets and than SurvPFN on 20, and a higher C-index on 21 and 16. There is no development dataset on which it is worse on both metrics than either of the two models.
With the inference steps of \cref{sec:arch}, it has the lower IBS on 21 and 22 datasets, and its iACE is 38\% and 36\% lower.
Neither single-event PFN is better than Cox on these datasets (IBS $+3.1\%$ and $+1.7\%$), whereas \crpfn{} is equal to Cox (IBS $-0.1\%$, C-index $+0.002$).

\paragraph{SurvSet datasets.}
These cohorts are smaller (26 to 1{,}000 rows). \crpfn{} has a lower IBS than SurvivalPFN on 20 of 22 datasets and than SurvPFN on 18. It is also better than Cox (IBS $-2.7\%$, better on 15 datasets; C-index $+0.013$, better on 16).
The gain is in discrimination and overall error. The calibration in the large of \crpfn{} is similar to that of the two single-event PFNs, and that of Cox is better.
The C-index difference to SurvPFN is not significant on this group alone ($+0.006$, $p=0.06$).
On the 13 disjoint datasets all differences have the same sign and a similar size.

\begin{table}[!htb]
\caption{Single-event survival by dataset group; same input for all models, plain single-context readout of \crpfn{}. IBS and iACE are multiplied by 100. ``SurvSet, disjoint'' leaves out the datasets that SurvivalPFN used for checkpoint selection and the cohorts that are also in our development benchmark.}
\label{tab:groupmeans}
\vskip 0.1in
\centering
\small
\begin{tabular}{lccccccccc}
\toprule
 & \multicolumn{3}{c}{Development (22)} & \multicolumn{3}{c}{SurvSet (22)} & \multicolumn{3}{c}{SurvSet, disjoint (13)} \\
\cmidrule(lr){2-4}\cmidrule(lr){5-7}\cmidrule(lr){8-10}
Method & IBS $\downarrow$ & C $\uparrow$ & iACE $\downarrow$ & IBS $\downarrow$ & C $\uparrow$ & iACE $\downarrow$ & IBS $\downarrow$ & C $\uparrow$ & iACE $\downarrow$ \\
\midrule
\crpfn{} (30.4M) & 15.77 & \textbf{0.667} & 4.09 & \textbf{14.99} & 0.681 & 5.03 & \textbf{15.52} & \textbf{0.670} & 5.27 \\
\crpfn{}, small (4.4M) & \textbf{15.73} & 0.666 & 3.60 & 15.06 & \textbf{0.682} & 4.81 & 15.63 & \textbf{0.670} & \textbf{5.05} \\
SurvPFN (4.5M) & 16.05 & 0.662 & 4.50 & 15.36 & 0.675 & 5.13 & 16.02 & 0.664 & 5.53 \\
SurvivalPFN (18.8M) & 16.27 & 0.644 & 4.68 & 15.78 & 0.664 & 5.13 & 16.33 & 0.642 & 5.08 \\
Cox & 15.79 & 0.665 & \textbf{2.78} & 15.41 & 0.668 & \textbf{4.69} & 16.11 & 0.650 & 5.14 \\
Kaplan--Meier & 17.60 & 0.500 & 2.79 & 17.92 & 0.500 & 5.02 & 18.23 & 0.500 & 5.38 \\
\bottomrule
\end{tabular}
\end{table}

\begin{table}[!htb]
\caption{Single-event survival: difference between \crpfn{} and each other method by dataset group. $\Delta$IBS is the relative difference in mean IBS in percent (below zero, \crpfn{} is better); $\Delta$C is the difference in mean C-index (above zero, \crpfn{} is better). ``Wins'' is the number of datasets on which \crpfn{} is better; $p$ is from a signed-rank test over datasets.}
\label{tab:grouppairs}
\vskip 0.1in
\centering
\footnotesize
\setlength{\tabcolsep}{4pt}
\begin{tabular}{lcccccccccccc}
\toprule
 & \multicolumn{6}{c}{\crpfn{} (30.4M)} & \multicolumn{6}{c}{\crpfn{}, small (4.4M)} \\
\cmidrule(lr){2-7}\cmidrule(lr){8-13}
Against & $\Delta$IBS & Wins & $p$ & $\Delta$C & Wins & $p$ & $\Delta$IBS & Wins & $p$ & $\Delta$C & Wins & $p$ \\
\midrule
\multicolumn{13}{l}{\emph{Development (22)}} \\
SurvivalPFN & $-3.1$ & 19 & $<$0.001 & $+0.023$ & 21 & $<$0.001 & $-3.4$ & 20 & $<$0.001 & $+0.022$ & 21 & $<$0.001 \\
SurvPFN & $-1.8$ & 20 & $<$0.001 & $+0.006$ & 16 & 0.016 & $-2.0$ & 19 & $<$0.001 & $+0.004$ & 14 & 0.121 \\
Cox & $-0.1$ & 9 & 0.824 & $+0.002$ & 12 & 0.147 & $-0.4$ & 11 & 0.483 & $+0.001$ & 11 & 0.609 \\
\midrule
\multicolumn{13}{l}{\emph{SurvSet (22)}} \\
SurvivalPFN & $-5.0$ & 20 & $<$0.001 & $+0.018$ & 19 & 0.003 & $-4.6$ & 21 & $<$0.001 & $+0.018$ & 20 & 0.001 \\
SurvPFN & $-2.4$ & 18 & 0.002 & $+0.006$ & 15 & 0.059 & $-2.0$ & 18 & 0.007 & $+0.007$ & 14 & 0.038 \\
Cox & $-2.7$ & 15 & 0.033 & $+0.013$ & 16 & 0.011 & $-2.3$ & 16 & 0.033 & $+0.014$ & 16 & 0.010 \\
\midrule
\multicolumn{13}{l}{\emph{SurvSet, disjoint (13)}} \\
SurvivalPFN & $-4.9$ & 11 & 0.005 & $+0.029$ & 12 & $<$0.001 & $-4.3$ & 12 & 0.005 & $+0.028$ & 12 & 0.002 \\
SurvPFN & $-3.1$ & 11 & 0.013 & $+0.007$ & 7 & 0.340 & $-2.4$ & 11 & 0.033 & $+0.006$ & 7 & 0.340 \\
Cox & $-3.6$ & 9 & 0.057 & $+0.020$ & 10 & 0.021 & $-2.9$ & 10 & 0.094 & $+0.019$ & 10 & 0.033 \\
\midrule
\multicolumn{13}{l}{\emph{All (44)}} \\
SurvivalPFN & $-4.0$ & 39 & $<$0.001 & $+0.020$ & 40 & $<$0.001 & $-4.0$ & 41 & $<$0.001 & $+0.020$ & 41 & $<$0.001 \\
SurvPFN & $-2.1$ & 38 & $<$0.001 & $+0.006$ & 31 & 0.004 & $-2.0$ & 37 & $<$0.001 & $+0.006$ & 28 & 0.008 \\
Cox & $-1.4$ & 24 & 0.062 & $+0.008$ & 28 & 0.003 & $-1.3$ & 27 & 0.027 & $+0.008$ & 27 & 0.018 \\
\bottomrule
\end{tabular}
\end{table}

\subsection{Results per Dataset}
\label{app:perdataset}

\begin{figure}[!htb]
\centering
\includegraphics[width=0.92\textwidth]{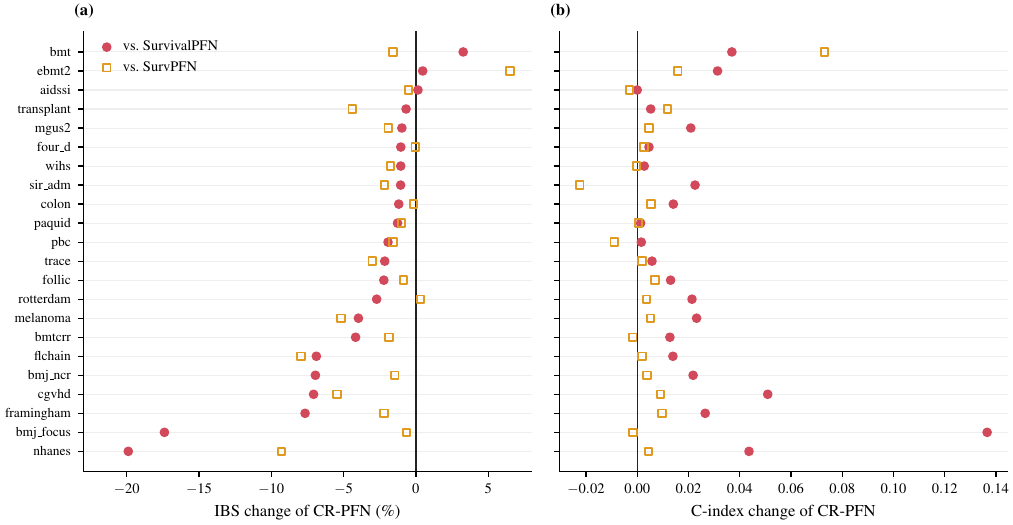}
\caption{Single-event survival (first event of any cause) on the 22 development datasets; all models receive the same input.
(a) IBS of \crpfn{} relative to SurvivalPFN and SurvPFN; left of zero, \crpfn{} is better. (b) Difference in C-index; right of zero, \crpfn{} is better.}
\label{fig:devsingle}
\end{figure}

\begin{figure}[!htb]
\centering
\includegraphics[width=0.92\textwidth]{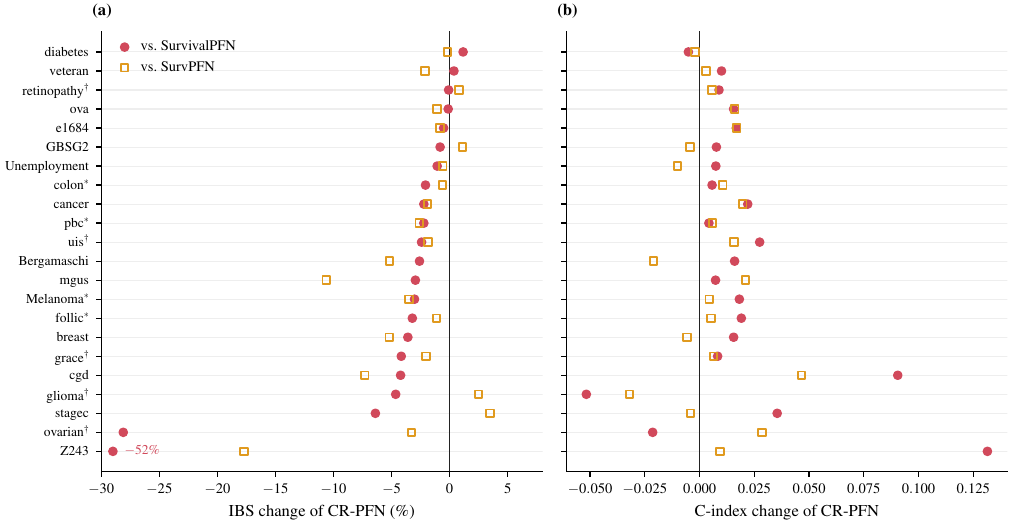}
\caption{Single-event survival on the 22 SurvSet datasets of the SurvPFN evaluation. Panels as in \cref{fig:devsingle}; the value for Z243 against SurvivalPFN ($-52\%$) is outside the axis.
$\dagger$ used by SurvivalPFN for checkpoint selection; $\ast$ same cohort as a competing-risk dataset of our development benchmark.}
\label{fig:survset}
\end{figure}

\cref{fig:devsingle,fig:survset} show the comparison of \cref{tab:single} on every dataset; \cref{app:numbers} gives the values.
The 22 datasets of the SurvPFN evaluation are taken from SurvSet 0.2.11 \citep{drysdale2022survset}:
Bergamaschi, breast, cancer, cgd, colon$^\ast$, diabetes, e1684, follic$^\ast$, GBSG2, glioma$^\dagger$, grace$^\dagger$, Melanoma$^\ast$, mgus, ova, ovarian$^\dagger$, pbc$^\ast$, retinopathy$^\dagger$, stagec, uis$^\dagger$, Unemployment, veteran and Z243
($\dagger$ used by SurvivalPFN for checkpoint selection; $\ast$ same cohort as a competing-risk dataset of our development benchmark).
Five of them have missing values; for all methods they are imputed with the training-fold median, with a missingness indicator column. The dataset follic records two event types, which both count as the event. Z243 has no censoring. The datasets diabetes and retinopathy have two rows per patient; as in the SurvPFN evaluation, the folds are not grouped by patient.

\subsection{Number of Training Rows}
\label{app:curve}

\begin{figure}[!htb]
\centering
\includegraphics[width=0.9\textwidth]{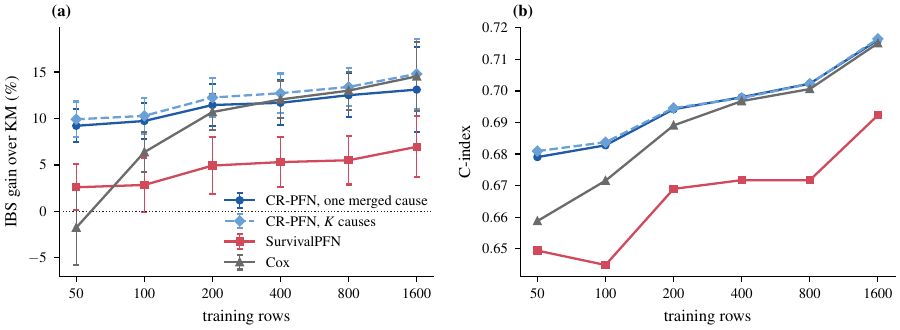}
\caption{Single-event survival against the number of training rows given to every method. (a) IBS improvement over Kaplan--Meier (KM), mean $\pm$ s.e. (b) Mean C-index. The means are over 11 development datasets up to 800 rows and over 6 datasets at 1{,}600 rows, so the last step also reflects the change of datasets.}
\label{fig:curve}
\end{figure}

On the 11 development datasets with at least 800 training rows we gave every method the same random subset of $n$ rows; six of them have enough rows for $n=1{,}600$. \cref{tab:curve,fig:curve} give the results.
\crpfn{} has a lower IBS than SurvivalPFN at every $n$ (on at least 9 of 11 datasets up to 800 rows, and on 6 of 6 at 1{,}600 rows) and a higher C-index on every dataset at every $n$.
With 50 rows it lowers the IBS of Cox by 8.7\% (10 of 11 datasets) and raises the C-index by 0.020 (9 of 11).
From 200 rows on the two are close: the IBS difference is between $-0.7\%$ and $+1.7\%$, and none of these differences is significant. With 1{,}600 rows Cox has the lower IBS on 5 of 6 datasets.
When \crpfn{} receives the $K$ causes instead of one merged cause, its IBS is lower by a further 0.5 to 2.2\% at every $n$. \cref{app:conservative} explains why.

\begin{table}[!htb]
\caption{Single-event survival against the number $n$ of training rows given to every method. IBS is multiplied by 100. ``$K$ causes'' is \crpfn{} with the cause labels in the context; all other columns use one merged cause. ``Wins'' counts datasets on which \crpfn{} with one merged cause is better on IBS / on the C-index.}
\label{tab:curve}
\vskip 0.1in
\centering
\footnotesize
\setlength{\tabcolsep}{3.6pt}
\begin{tabular}{rccccccccccc}
\toprule
 & & \multicolumn{4}{c}{IBS $\downarrow$} & \multicolumn{4}{c}{C-index $\uparrow$} & \multicolumn{2}{c}{Wins against} \\
\cmidrule(lr){3-6}\cmidrule(lr){7-10}\cmidrule(lr){11-12}
$n$ & Datasets & \crpfn{} & $K$ causes & SurvivalPFN & Cox & \crpfn{} & $K$ causes & SurvivalPFN & Cox & SurvivalPFN & Cox \\
\midrule
50 & 11 & 14.36 & \textbf{14.27} & 15.25 & 15.73 & 0.679 & \textbf{0.681} & 0.649 & 0.659 & 11 / 11 & 10 / 9 \\
100 & 11 & 14.16 & \textbf{14.08} & 15.04 & 14.56 & 0.683 & \textbf{0.684} & 0.645 & 0.672 & 11 / 11 & 7 / 8 \\
200 & 11 & 13.84 & \textbf{13.71} & 14.59 & 13.93 & 0.694 & \textbf{0.695} & 0.669 & 0.689 & 10 / 11 & 5 / 8 \\
400 & 11 & 13.78 & \textbf{13.62} & 14.53 & 13.72 & \textbf{0.698} & \textbf{0.698} & 0.672 & 0.697 & 9 / 11 & 5 / 9 \\
800 & 11 & 13.63 & \textbf{13.49} & 14.49 & 13.57 & \textbf{0.702} & \textbf{0.702} & 0.672 & 0.701 & 11 / 11 & 4 / 7 \\
1{,}600 & 6 & 12.51 & \textbf{12.24} & 13.16 & 12.30 & 0.716 & \textbf{0.717} & 0.692 & 0.715 & 6 / 6 & 1 / 3 \\
\bottomrule
\end{tabular}
\end{table}

\subsection{One Synthetic Task with Known Truth}
\label{app:example}

\begin{figure}[!htb]
\centering
\includegraphics[width=0.8\textwidth]{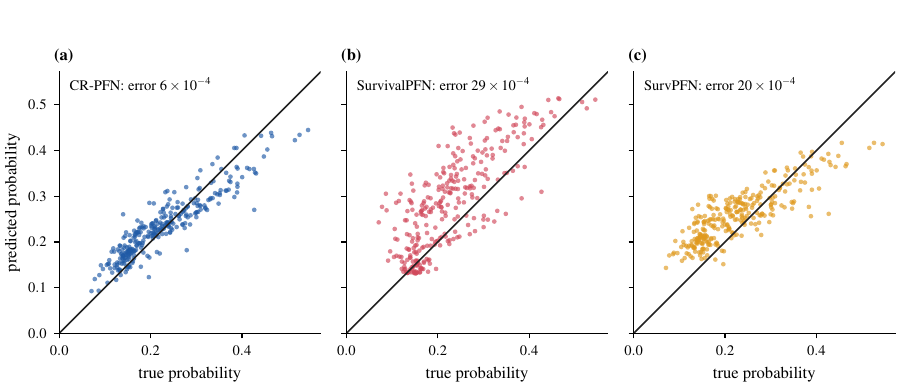}
\caption{One synthetic task with known truth: predicted against true event probability at the last time point for its 300 test patients. The task was selected by a fixed rule, as the median task of the unstructured-hazard family by the difference in error between \crpfn{} and SurvivalPFN. The error is the mean squared error to the true curve over all time points.}
\label{fig:example}
\end{figure}

\cref{fig:example} shows the predictions of the three in-context models on one synthetic task where the true survival curve of every patient is known. It illustrates the average difference of \cref{fig:single}b. The predictions of \crpfn{} are closer to the diagonal than those of SurvivalPFN and SurvPFN.

\subsection{The Single-Event Results Are Conservative}
\label{app:conservative}

In the single-event comparisons \crpfn{} receives one cause, which is outside its training range of two to six causes.
When the development datasets are given with their $K\ge2$ causes instead of one merged cause, the all-cause prediction of \crpfn{} improves: the IBS is lower on 19 of 22 datasets, and the iACE$\times100$ falls from 4.09 to 3.12 ($-24\%$; \cref{fig:cause}b).

This gain does not come from the cause information. With the cause labels randomly permuted among the events, the all-cause prediction is as good as with the true labels (iACE$\times100$ 3.10; IBS better on 11 of 22 datasets).
It comes from an input inside the training range.
On synthetic tasks, where the causes differ more, the true labels do help: permuted labels raise the all-cause error to the truth by 12\% (worse on 568 of 864 tasks).

\section{Additional Analyses of the Gain}
\label{app:why}

\subsection{Cause-Label Permutation}
\label{app:perm}

The permutation of \cref{sec:why} exchanges the cause labels among the events of a training fold. The times, the event indicator and the number of events per cause stay the same, so only the link between a patient and a cause is lost. On average 38\% of the event labels change. We use three permutations and average the metrics.

\begin{figure}[!htb]
\centering
\includegraphics[width=\textwidth]{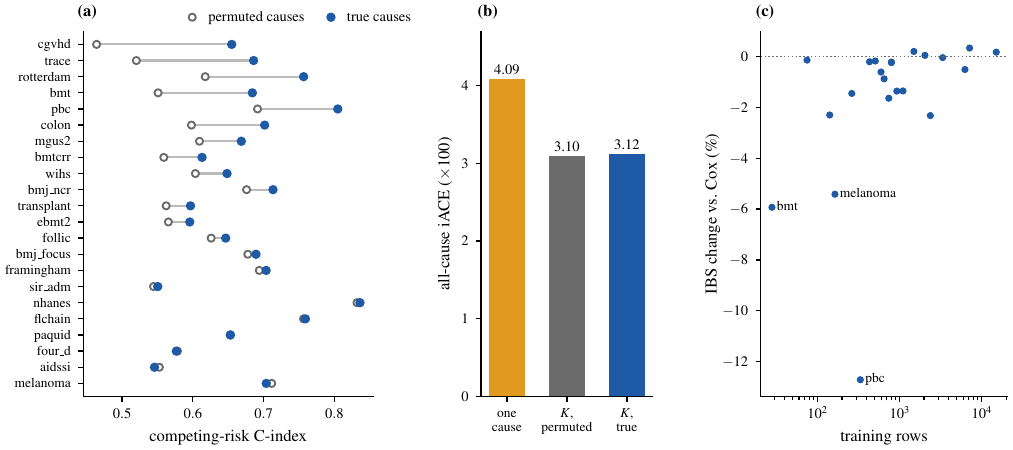}
\caption{Analyses on the 22 development datasets. (a) Competing-risk C-index of \crpfn{} with permuted and with true cause labels in the context. (b) All-cause calibration error (iACE) of \crpfn{} when the context has one merged cause, $K$ permuted causes, or $K$ true causes. (c) IBS of \crpfn{} relative to cause-specific Cox against the number of training rows; below zero, \crpfn{} is better.}
\label{fig:cause}
\end{figure}

All six metrics are worse with permuted labels (\cref{tab:perm}). \cref{fig:cause}a shows the C-index on every dataset.
There is no loss on melanoma, aidssi and four\_d, and almost none on paquid, flchain and nhanes. The size of the loss cannot be compared directly between datasets, because fewer labels change when one cause dominates.
On the synthetic tasks the per-cause error to the true CIFs rises from $34\times10^{-4}$ to $73\times10^{-4}$, and it is about twice as large in each of the six generator families.

\begin{table}[!htb]
\caption{Competing-risk metrics of \crpfn{} with true and with permuted cause labels in the context (22 development datasets, plain readout, mean over three permutations). ``Better'' is the number of datasets on which the true labels are better; $p$ is from a signed-rank test over datasets.}
\label{tab:perm}
\vskip 0.1in
\centering
\small
\begin{tabular}{lcccc}
\toprule
Metric & True causes & Permuted causes & Better & $p$ \\
\midrule
IBS $\times100$ $\downarrow$ & \textbf{9.03} & 9.15 & 21 of 22 & $<$0.001 \\
C-index $\uparrow$ & \textbf{0.672} & 0.620 & 19 of 22 & $<$0.001 \\
iAUC $\uparrow$ & \textbf{0.696} & 0.648 & 18 of 22 & $<$0.001 \\
iACE $\times100$ $\downarrow$ & \textbf{2.25} & 2.43 & 18 of 22 & 0.004 \\
NLL $\downarrow$ & \textbf{1.658} & 1.680 & 22 of 22 & $<$0.001 \\
GCE $\times100$ $\downarrow$ & \textbf{4.30} & 4.47 & 18 of 22 & 0.028 \\
\bottomrule
\end{tabular}
\end{table}

\subsection{Hypotheses on Where the Joint Model Helps}
\label{app:hypotheses}

Before the stratified analysis of \cref{sec:why} we wrote down three hypotheses. The effect in all three is the relative IBS difference.
\begin{enumerate}
\setlength{\itemindent}{0.8em}
\item[(H1)] The advantage over Cox shrinks with the number of training rows. This holds ($\rho=0.56$, $p=0.007$). The mean difference is $-2.9\%$ on the smaller half of the datasets and $-0.5\%$ on the larger half.
\item[(H2)] The advantage over SurvivalPFN per cause grows with the strength of competition, measured by the total mass of \cref{app:marginals}. This does not hold ($\rho=0.22$, $p=0.33$). The sign is opposite to the hypothesis: the mean difference is $-6.2\%$ on the half with weaker competition and $-4.2\%$ on the half with stronger competition.
\item[(H3)] The advantage over Cox is larger for causes with fewer events. The direction agrees, but the effect is not significant ($\rho=0.22$, $p=0.11$, 52 causes). The mean difference is $-1.7\%$ for the causes with fewer events and $-0.8\%$ for the others.
\end{enumerate}
All other associations, including the concentration of the C-index gain on rare causes, are exploratory; we computed about 100 of them.
For the rare causes, the C-index of \crpfn{} is higher than that of SurvivalPFN per cause for 25 of the 26 causes below the median share of events (mean $+0.081$) and for 19 of the 26 causes above it (mean $+0.011$).

\subsection{Prior Swap}
\label{app:priorswap}

\begin{figure}[!htb]
\centering
\includegraphics[width=\textwidth]{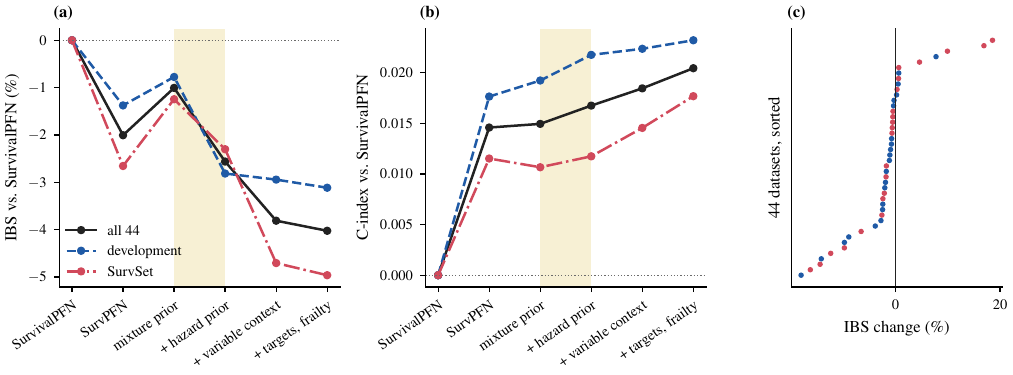}
\caption{Prior swap on 44 single-event datasets. (a, b) Mean IBS and C-index relative to SurvivalPFN for SurvPFN and for \crpfn{} checkpoints that share network, initial state and training budget: mixture prior, hazard prior (shaded step: only the prior changes), variable context sizes, and exact targets with frailty (paper model). (c) IBS change from the mixture to the hazard prior on each dataset; blue: development, red: SurvSet.}
\label{fig:priorswap}
\end{figure}

\cref{tab:priorswap,fig:priorswap} give the single-event results of the ablation checkpoints of \cref{tab:ablation} on the 44 datasets of \cref{tab:single}, with one merged cause and the plain readout.
The checkpoints share network, initial weights, schedule and number of tasks. Only the prior changes between the first two \crpfn{} rows.
An unstructured random-network log-hazard prior is 0.006 lower in C-index than the unified prior at 150{,}000 tasks (worse on 33 of 44 datasets, $p<0.001$).

\cref{tab:decomp} divides the final gap to each single-event PFN into the steps of \cref{tab:priorswap}. The shares depend on the order in which the steps are added, so they describe this sequence and are not a unique attribution.
The advantage over SurvPFN is due to the prior and the training recipe: with the mixture prior the \crpfn{} network has a 1.0\% higher IBS than SurvPFN and the same C-index.
The advantage over SurvivalPFN has two parts. In overall error, the prior is the largest single step. In ranking, most of the gap is already present with the mixture prior, so it comes from the remaining differences in network and training.

\begin{table}[!htb]
\caption{Single-event survival on 44 datasets for \crpfn{} checkpoints that differ in one step of the recipe or in size. IBS and iACE are multiplied by 100.}
\label{tab:priorswap}
\vskip 0.1in
\centering
\small
\begin{tabular}{lrccc}
\toprule
Model & Parameters & IBS $\downarrow$ & C-index $\uparrow$ & iACE $\downarrow$ \\
\midrule
SurvivalPFN & 18.8M & 16.03 & 0.654 & 4.91 \\
SurvPFN & 4.5M & 15.70 & 0.669 & 4.82 \\
\crpfn{} network, mixture prior, fixed context size & 30.4M & 15.86 & 0.669 & 6.08 \\
\quad + unified hazard prior (Eq.~\ref{eq:hazard}) & 30.4M & 15.61 & 0.671 & 4.27 \\
\quad + variable context size & 30.4M & 15.41 & 0.672 & 4.27 \\
\quad + exact joint targets + shared frailty (paper model) & 30.4M & \textbf{15.38} & \textbf{0.674} & 4.56 \\
\quad same recipe, smaller network & 4.4M & 15.39 & \textbf{0.674} & 4.20 \\
Cox & -- & 15.60 & 0.667 & \textbf{3.74} \\
\bottomrule
\end{tabular}
\end{table}

\begin{table}[!htb]
\caption{Share of the gap between \crpfn{} (30.4M) and each single-event PFN that is added by each step, 44 single-event datasets. A negative share means that \crpfn{} is worse than the single-event PFN at this step.}
\label{tab:decomp}
\vskip 0.1in
\centering
\small
\begin{tabular}{lcccc}
\toprule
 & \multicolumn{2}{c}{Gap to SurvivalPFN} & \multicolumn{2}{c}{Gap to SurvPFN} \\
\cmidrule(lr){2-3}\cmidrule(lr){4-5}
Step & IBS & C-index & IBS & C-index \\
\midrule
Network and training, with the mixture prior & 25\% & 73\% & $-50\%$ & 6\% \\
\quad + unified hazard prior (Eq.~\ref{eq:hazard}) & 39\% & 9\% & 77\% & 31\% \\
\quad + variable context size & 31\% & 8\% & 62\% & 29\% \\
\quad + exact joint targets + shared frailty & 5\% & 10\% & 11\% & 34\% \\
\midrule
Total gap (IBS$\times100$; C-index) & $-0.65$ & $+0.020$ & $-0.32$ & $+0.006$ \\
\bottomrule
\end{tabular}
\end{table}

\subsection{Evidence on the Prior}
\label{app:priorevidence}

This section asks why the prior of \cref{sec:prior} is better than earlier ones. The decision rules for transfer, gaps and evidence were fixed before we computed them; the comparison with Cox and \cref{tab:oneform} were added afterwards. All use trained checkpoints or saved results, and none uses the held-out benchmark.

\paragraph{One formula is not sufficient.}
A natural explanation is that one formula is better than a set of separate generators, because it leaves no gaps between them. \cref{tab:oneform} lists every comparison of a one-formula prior with a mixture from the development of \crpfn{}.
One formula alone does not explain the result. The two priors that generate event times directly from monotone Bernstein maps, one of them the event law of SurvivalPFN, are the worst. The prior that first draws the time and then the cause is also worse than the mixture. Priors that define hazards are equal to the mixture or better.
The mixtures themselves contain mostly hazard-based generators. This agrees with \citet{qi2026survivalpfn}, who found no clear advantage of a mixture of their priors over their best single prior.
The prior of this paper and its unstructured variant share the features and the censoring, so at 150{,}000 tasks a part of the gain over the mixture belongs to these parts and not to the hazard. The structure of \cref{eq:hazard} adds 0.011 in C-index to that. These parts alone do not explain the gain at 600{,}000 tasks: a mixture with only the features changed, or only the observation process (number of causes, context size and censoring), was not clearly better than the original mixture (IBS $-0.2\%$ and $+0.6\%$, $p>0.4$).

\begin{table}[!htb]
\caption{One-formula priors against a mixture of generators on the 22 development datasets. Both models of a row have the same network size and the same number of synthetic tasks; mixture and network differ between rows. Negative IBS changes favor the one-formula prior; brackets: bootstrap 95\% intervals over datasets. ``Better'' counts datasets with a lower IBS.}
\label{tab:oneform}
\vskip 0.1in
\centering
\small
\begin{tabular}{llllcc}
\toprule
One-formula prior & Size & Tasks & IBS change & Better & C-index change \\
\midrule
Event law of SurvivalPFN, extended to $K$ causes & 5.0M & 0.6M & $+8.0\%$ $[+5.1,+11.4]$ & 1 & $-0.121$ \\
Competing Bernstein event times & 30M & 0.6M & $+3.5\%$ $[+1.8,+5.4]$ & 4 & $-0.022$ \\
Event time first, then the cause & 30M & 0.6M & $+1.8\%$ $[+0.8,+2.9]$ & 5 & $-0.017$ \\
Earlier version of the hazard formula & 30M & 0.3M & $+0.3\%$ $[-0.1,+0.7]$ & 8 & $+0.002$ \\
Piecewise hazard from a random network & 30M & 0.6M & $+0.1\%$ $[-0.6,+0.9]$ & 9 & $+0.006$ \\
Unstructured hazard, features and censoring of this paper & 30M & 0.15M & $-2.0\%$ $[-3.5,-0.8]$ & 16 & $+0.017$ \\
Hazard formula (Eq.~\ref{eq:hazard}) & 30M & 0.15M & $-2.2\%$ $[-3.5,-1.2]$ & 19 & $+0.028$ \\
Hazard formula (Eq.~\ref{eq:hazard}) & 30M & 0.6M & $-0.9\%$ $[-1.5,-0.3]$ & 17 & $+0.018$ \\
\bottomrule
\end{tabular}
\end{table}

\paragraph{The data that a prior generates.}
We drew about 250 tasks with 358 context rows from each of four priors and fitted Cox to every task. The endpoint is the first event of any cause. The gain of Cox is the relative reduction of the IBS against Kaplan--Meier; on synthetic tasks the IBS is the expected one, computed from the true curve, and on real data Cox uses the full training fold (\cref{fig:priorsize}b).
Cox improves on Kaplan--Meier on 39 of 44 real datasets, on 92\% of the tasks from our prior and on 84\% of those from the unstructured hazard, but on 47\% of the tasks from the six-family mixture and 21\% of those from the released prior of SurvivalPFN.
The distance between the distributions of the gain on synthetic and on real data (Wasserstein, in percentage points) is 3.9 for our prior (95\% interval 2.5 to 7.6), 5.4 for the unstructured hazard (2.5 to 10.2), 11.2 for the mixture (7.1 to 16.0) and 16.0 for the prior of SurvivalPFN (11.8 to 21.0). The first two are not clearly different from each other. On the 25 real datasets with 150 to 1{,}000 training rows the order of these two is reversed (5.2 and 2.2), and the mixture (8.3) and the prior of SurvivalPFN (13.6) remain the most distant.
The number of columns does not explain the result: with at most five columns, Cox helps on 99\% of the tasks from our prior and on 36\% of those from the prior of SurvivalPFN.
The covariates are informative in all four priors: the true curve improves the IBS by a median of 17\%, 14\%, 5\% and 8\%. In the last two priors, however, this information is mostly not of the kind that a regression on the log-hazard can find in 358 rows.
On real data it is, so a model trained on such tasks learns to trust the covariates too little or in the wrong form. The last step is our interpretation.

\begin{figure}[!htb]
\centering
\includegraphics[width=\textwidth]{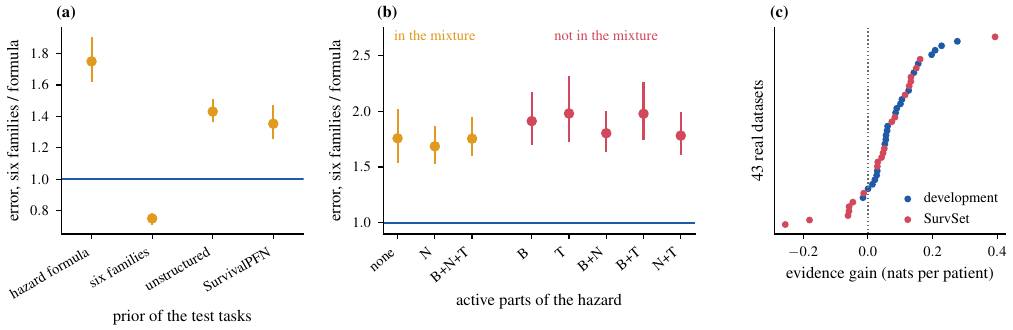}
\caption{Two checkpoints that share network, initial state and number of tasks, trained on the hazard formula of \cref{eq:hazard} or on the six-family mixture. (a) Error of the mixture-trained model divided by that of the formula-trained model on tasks from four priors, first event of any cause. (b) The same ratio, for all causes, on eight versions of the same 100 tasks. B: baseline hazard not constant; N: non-linear covariate effect; T: covariate effect changes over time. (c) Difference in log evidence for real datasets; above zero, the data are more probable under the hazard formula. Bars: bootstrap 95\% intervals over tasks.}
\label{fig:priorevidence}
\end{figure}

\paragraph{Transfer between priors.}
We scored the checkpoints on the same tasks (\cref{tab:transfer,fig:priorevidence}a). Each of the two 0.6M-task models is better on its own prior, but the losses are not symmetric: the mixture-trained model has a 1.75 times larger error than the formula-trained model on formula tasks (95\% interval 1.62 to 1.91), and the formula-trained model has a 1.33 times larger error on mixture tasks (1.27 to 1.40).
On tasks from two priors that neither model has seen, the formula-trained model is better: its error is 30\% lower on the unstructured hazard (215 of 250 tasks) and 26\% lower on the released prior of SurvivalPFN (198 of 247).
The hazard formula also transfers better than the unstructured hazard at equal training. It is better on formula and mixture tasks and, for the first event, even on the tasks of the unstructured prior itself (13\% lower error), and 3\% worse on the prior of SurvivalPFN.
On that prior the mean error of every model is above that of Kaplan--Meier, so its tasks are hard to learn from 358 rows.

\begin{table}[!htb]
\caption{Mean squared error ($\times10^4$) to the true survival curve on tasks from four priors, first event of any cause, 358 context rows. The first two pairs of rows differ only in the training prior. The last three rows are for orientation: SurvivalPFN also differs in network and training, and a few tasks with large errors dominate its mean on its own prior (median 236, against 202 for the hazard formula at 0.6M tasks and 143 for Kaplan--Meier).}
\label{tab:transfer}
\vskip 0.1in
\centering
\small
\begin{tabular}{llcccc}
\toprule
 & & \multicolumn{4}{c}{Prior of the test tasks} \\
\cmidrule(lr){3-6}
Training prior & Tasks & Hazard formula & Six families & Unstructured hazard & SurvivalPFN \\
\midrule
Hazard formula & 0.6M & \textbf{64} & 65 & \textbf{101} & \textbf{271} \\
Six families & 0.6M & 112 & \textbf{49} & 145 & 367 \\
\midrule
Hazard formula & 0.15M & \textbf{81} & \textbf{72} & \textbf{117} & 278 \\
Unstructured hazard & 0.15M & 118 & 90 & 135 & \textbf{269} \\
\midrule
SurvivalPFN (released) & -- & 131 & 77 & 141 & 357 \\
Cox & -- & 86 & 113 & 130 & 290 \\
Kaplan--Meier & -- & 343 & 140 & 276 & 229 \\
\bottomrule
\end{tabular}
\end{table}

\paragraph{Gaps between the families.}
The hazard families of the mixture fix some combinations of properties. For example, a baseline hazard that is not constant occurs only together with non-linear effects that change over time. The hazard formula varies the three properties separately.
We generated 100 tasks in all eight combinations and kept everything else the same (\cref{fig:priorevidence}b). The mixture-trained model loses 5.7\% more accuracy on the five combinations that its hazard families do not contain (95\% interval 2.2 to 9.4\%).
So the gaps exist, but they are a small part of the difference: the error of the mixture-trained model is 1.7 to 2.0 times larger in every cell, also in those that the mixture contains. The rest comes from the other parts of the two generators, which differ in features, censoring and the laws of their parameters.

\paragraph{Evidence of real data.}
The sum of the log predictive densities of successive blocks of patients is the log marginal likelihood of a dataset under the prior of the model, up to the approximation error of the network. We gave the two models the first 32 patients of a dataset, let them predict the next patients, and doubled the context until all patients (at most 1{,}600) were used, in three random orders.
The data are more probable under the hazard formula on 35 of 43 datasets (mean gain 0.069 nats per patient, $p<0.001$; \cref{fig:priorevidence}c).
Both models were trained with 358 rows. For the two blocks closest to this size, the hazard formula is better on 28 of 29 datasets (0.101 nats). With only 32 rows, far below the training range, the mixture is better on 31 of 43.
Between the hazard formula and the unstructured hazard the difference is small (0.005 nats per patient, higher on 32 of 43 datasets, $p=0.04$).

\paragraph{What remains open.}
The mixture and the hazard formula differ in the whole generator. These results show that our prior is closer to real data and transfers better. They do not isolate the effect of a continuous formula.

\subsection{Model Size}
\label{app:size}

\begin{figure}[!htb]
\centering
\includegraphics[width=\textwidth]{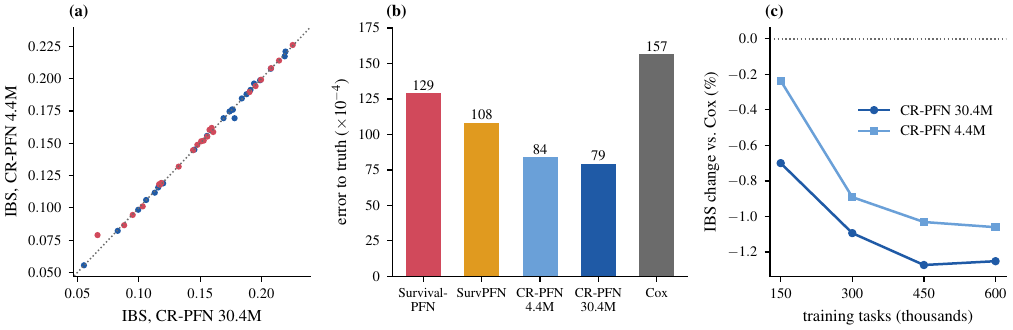}
\caption{The 4.4M-parameter \crpfn{} against the 30.4M-parameter model. (a) Single-event IBS on each of 44 datasets; blue: development, red: SurvSet. (b) Error to the true survival curve on 861 synthetic tasks, single-event input for all models. (c) Competing-risk IBS relative to cause-specific Cox on 22 development datasets during training.}
\label{fig:size}
\end{figure}

Of the 4.4M-parameter model only the network size and the initial weights differ from the main model. It has width 192, 6 layers, 4 heads and an MLP width of 768 (4{,}414{,}983 parameters; SurvPFN has 4{,}479{,}592). It was trained on the same 600{,}000 synthetic tasks, in the same order, with the same targets, schedule and hardware as the main model, and took 7.3 hours on two A100 GPUs instead of about 20. The main model started from a shared initial state that does not fit the smaller network; the small model was initialized from the same seed. We evaluate its final checkpoint, without selection (\cref{fig:size}).

On the 44 single-event datasets the small model keeps 95 to 98\% of the advantage of the 30.4M model over the two single-event PFNs (\cref{tab:grouppairs}).
On the competing-risk development benchmark, with the inference steps, it has IBS$\times100$ 9.00 and C-index 0.670, against 8.98 and 0.673 for the 30.4M model. It is still better than Cox (IBS $-1.7\%$, lower on 14 of 22 datasets, $p=0.016$) and than SurvivalPFN per cause (IBS $-5.5\%$, lower on 21 of 22).
The single-event advantage over SurvPFN and SurvivalPFN is therefore not a consequence of model size. A larger network still helps where the evaluation is sharper: on synthetic tasks the small model has 6\% more error to the true survival curve (single-event input) and 8\% more error to the true CIFs (competing-risk input).

\begin{figure}[!htb]
\centering
\includegraphics[width=0.78\textwidth]{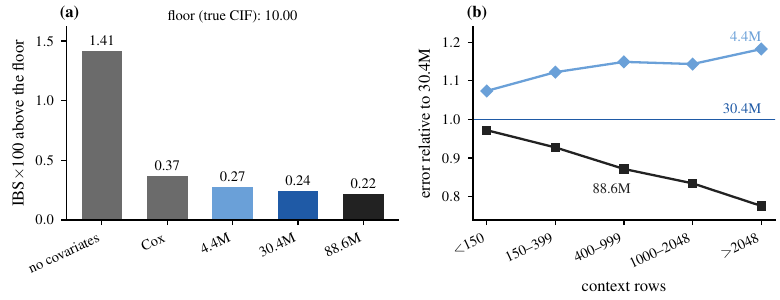}
\caption{Model size on synthetic tasks with known CIFs. (a) Distance of the expected IBS to that of the true CIF, 436 tasks shaped like the development datasets, mean over the 22 shapes. (b) Mean squared error to the true CIF relative to the 30.4M model, by number of context rows, all 1{,}011 tasks.}
\label{fig:sizefloor}
\end{figure}

\paragraph{Noise floor and size.}
Real data cannot show how close a model is to the truth, because the outcomes are random. We therefore scored three model sizes on 1{,}011 further synthetic tasks with known CIFs: 436 with the numbers of rows, columns and causes and the censoring of the 22 development datasets, and 575 with other shapes (\cref{fig:sizefloor}).
On the first group, the IBS$\times100$ of the true CIF is 10.00. No model can be better on average. The covariate-free estimate has 11.42 and Cox 10.37, so Cox removes 74\% of the avoidable error. The 4.4M, 30.4M and 88.6M models remove 81, 83 and 85\%.
The error to the true CIF shows the order of the sizes clearly. Relative to the 30.4M model it is 11.4\% higher for the 4.4M model (worse on 21 of 22 shapes) and 9.9\% lower for the 88.6M model (better on 20 of 22). In IBS these are changes of $+0.3$ and $-0.2\%$. The other shapes give the same order, with IBS changes of 0.3 to 0.5\% for each step.
The effect of size grows with the number of context rows: the 88.6M model has 3\% less error than the 30.4M model below 150 rows, 13\% less between 400 and 999, and 22\% less above 2{,}048. With few rows the information in the context is the limit; with many rows the network is.
The 88.6M model also saw more tasks, a widened prior and longer contexts, so its gain is not due to size alone.

A small network is therefore sufficient for the present benchmarks because our prior makes the task learnable and because outcome noise hides the rest, not because the task is simple. With the event law of SurvivalPFN, a 5.0M network reaches an IBS$\times100$ of 9.91 after 0.6M tasks and 9.47 after 6M; the same network trained on a mixture of hazard laws reaches 9.17 after 0.6M, and the 4.4M \crpfn{} 9.05. From this law to the hazard-law mixture the IBS falls by 7.4\%, from 4.4M to 88.6M parameters by 0.4\%.

\paragraph{The 88.6M-parameter model on real data.}
The 88.6M-parameter model of \cref{sec:ablation} was trained with a widened version of the prior on up to 6M tasks with contexts of up to 4{,}096 rows. We use its checkpoint at 5M tasks, which was chosen on the development benchmark by a fixed rule. There its IBS is 0.2\% lower than that of the 30.4M model (15 of 22 datasets) and its C-index is 0.001 higher. \cref{app:looks} gives the held-out results.

\FloatBarrier
\section{Extended Discussion}
\label{app:discussion}

\paragraph{What the experiments separate.}
The comparison of \cref{sec:spfn} is between complete systems. The other experiments separate a part of the effects.
\begin{itemize}
\item \emph{The joint output does not explain the single-event results.} On the single-event task it plays no role, and \crpfn{} is still better than both single-event PFNs, at the same input (\cref{app:groups}) and at the same model size (\cref{app:size}).
\item \emph{The prior is the largest single factor for error and calibration.} On the single-event task it adds 39\% of the gain in IBS over SurvivalPFN, and the remaining differences in network and training explain most of the better ranking against SurvivalPFN (\cref{app:priorswap}).
\item \emph{The cause labels are used.} On competing-risk targets the predictions of \crpfn{} get worse when the labels are permuted (\cref{app:perm}). The gain in ranking over SurvivalPFN per cause is largest on rare causes, where a model applied cause by cause sees few events.
\end{itemize}

\paragraph{What they do not separate.}
We did not train a single-event version of \crpfn{}. A single-event model with our backbone, prior family and budget would be needed to measure the effect of the joint output alone.
The explanation that a rare cause borrows strength from the frequent causes was not tested directly; a test would need a prior in which the causes share nothing.

\makeatletter\setlength{\@fptop}{0pt}\makeatother
\section{Numerical Results for Every Dataset}
\label{app:numbers}

\cref{tab:numdevibs,tab:numdevc,tab:numext,tab:numsedev,tab:numsess} give the IBS and the C-index of every method on every dataset. Each value is the mean over the test folds of the dataset (five folds; four for cgvhd), and the last row is the mean over the datasets.
Bold marks the best value in a row, including ties at the printed precision; the counts in the text use the exact values.

\paragraph{Competing risks.}
On the development benchmark \crpfn{} has the lowest IBS of the eleven methods on 15 of 22 datasets and the highest C-index on 11.
Its IBS is never more than 0.7\% above that of the best method. For every other method this gap is above 7\% on at least one dataset.
\crpfn{} is worse than Cox on both metrics on three datasets (ebmt2, nhanes and trace).
On the held-out benchmark it has the lowest IBS on 10 of 12 datasets and the highest C-index on 5. Its IBS is again within 0.7\% of the best method, and it is worse than Cox on both metrics on two datasets (crash2 and epileptic).
The dataset bmt has one covariate, so most methods rank its patients in the same way.

\paragraph{Single-event survival.}
Here the comparison with Cox is closer. On the development datasets with the any-event endpoint, Cox has the lowest IBS on 11 of 22 datasets and one of the two \crpfn{} models on 7. The largest gap of the 30.4M model to the best method is 7.6\%, on ebmt2.
On the smaller SurvSet datasets, one of the two \crpfn{} models has the lowest IBS on 13 of 22 datasets and Cox on 5. The largest gap is on Z243, where Cox is best and all in-context models are clearly worse.

\begin{table}[!htb]
\caption{Integrated Brier score ($\times100$, lower is better) on the 22 development datasets. SurvPFN and SurvivalPFN are applied per cause. Cox: cause-specific Cox; FG: Fine--Gray; EST: extra survival trees; GB: gradient boosting; RSF: random survival forest; NFG: Neural Fine--Gray; AJ: Aalen--Johansen.}
\label{tab:numdevibs}
\vskip 0.1in
\centering
\footnotesize
\setlength{\tabcolsep}{4pt}
\begin{tabular}{lccccccccccc}
\toprule
Dataset & \crpfn{} & SurvPFN & SurvivalPFN & Cox & FG & EST & GB & RSF & NFG & DeepHit & AJ \\
\midrule
aidssi & \textbf{13.96} & 14.13 & 14.02 & 14.16 & 14.15 & 14.01 & 13.99 & 14.00 & 14.04 & 14.14 & 14.15 \\
bmj\_focus & \textbf{6.74} & 7.02 & 6.92 & 6.76 & 6.76 & 6.84 & 6.86 & 7.10 & 6.96 & 6.93 & 7.19 \\
bmj\_ncr & \textbf{5.51} & 5.80 & 5.99 & 5.52 & \textbf{5.51} & \textbf{5.51} & 5.59 & 5.73 & 5.71 & 5.67 & 5.76 \\
bmt & \textbf{13.29} & 14.70 & 14.18 & 14.13 & 14.18 & 14.23 & 14.14 & 14.24 & 15.26 & 15.43 & 14.65 \\
bmtcrr & \textbf{13.89} & 14.42 & 14.33 & 14.22 & 14.32 & 14.20 & 14.07 & 14.44 & 15.08 & 15.21 & 14.45 \\
cgvhd & 9.33 & 11.96 & 9.32 & 9.34 & \textbf{9.27} & 9.53 & 9.78 & 9.58 & 12.65 & 9.68 & 9.36 \\
colon & \textbf{9.14} & 9.26 & 9.45 & 9.30 & 9.30 & 9.38 & 9.43 & 9.28 & 9.94 & 9.94 & 10.19 \\
ebmt2 & 3.47 & 4.84 & 3.51 & \textbf{3.46} & \textbf{3.46} & 3.50 & 3.48 & 3.50 & 3.49 & 3.47 & 3.49 \\
flchain & \textbf{3.67} & 4.06 & 3.82 & 3.69 & 3.72 & 3.69 & 3.81 & 3.72 & 3.69 & 3.71 & 4.04 \\
follic & \textbf{12.35} & 12.61 & 12.74 & 12.37 & 12.38 & 12.54 & 12.49 & 13.17 & 12.59 & 13.14 & 12.69 \\
four\_d & \textbf{11.80} & 11.94 & 12.28 & 11.82 & 11.83 & 12.04 & 11.85 & 12.74 & 11.83 & 11.95 & 11.90 \\
framingham & \textbf{7.23} & 7.43 & 7.43 & \textbf{7.23} & 7.25 & 7.30 & 7.45 & 7.30 & 7.32 & 7.45 & 7.85 \\
melanoma & \textbf{6.51} & 6.80 & 6.63 & 6.89 & 6.84 & 6.60 & 6.78 & 6.86 & 6.95 & 6.81 & 7.17 \\
mgus2 & \textbf{10.12} & 10.42 & 11.00 & 10.25 & 10.31 & 10.23 & 10.20 & 10.30 & 10.50 & 11.15 & 11.72 \\
nhanes & \textbf{2.39} & 2.72 & 2.47 & \textbf{2.39} & 2.40 & 2.40 & 2.47 & 2.40 & \textbf{2.39} & 2.41 & 2.64 \\
paquid & \textbf{8.83} & 9.14 & 8.94 & \textbf{8.83} & 8.85 & 9.04 & 8.92 & 9.64 & \textbf{8.83} & 8.91 & 9.19 \\
pbc & \textbf{5.98} & 6.43 & 6.46 & 6.85 & 6.75 & 6.63 & 6.42 & 6.31 & 7.36 & 7.48 & 9.06 \\
rotterdam & \textbf{8.96} & 9.18 & 9.40 & 9.17 & 9.19 & 9.08 & 9.12 & 8.98 & 9.04 & 9.83 & 10.38 \\
sir\_adm & \textbf{12.29} & 12.40 & 12.49 & 12.37 & 12.45 & 12.47 & 12.50 & 13.75 & 13.56 & 13.73 & 13.28 \\
trace & 8.75 & 9.04 & 12.48 & \textbf{8.73} & \textbf{8.73} & 8.88 & 8.79 & 9.49 & 8.91 & 9.48 & 10.05 \\
transplant & \textbf{7.49} & 8.60 & 8.77 & 7.56 & 7.70 & 7.50 & 7.51 & \textbf{7.49} & 7.88 & 8.90 & 9.46 \\
wihs & 15.98 & 16.66 & 16.73 & 16.20 & 16.43 & \textbf{15.97} & 16.14 & 16.75 & 16.76 & 16.76 & 17.43 \\
\midrule
Mean & \textbf{8.98} & 9.52 & 9.52 & 9.15 & 9.17 & 9.16 & 9.17 & 9.40 & 9.58 & 9.64 & 9.82 \\
\bottomrule
\end{tabular}
\end{table}

\begin{table}[!htb]
\caption{C-index (higher is better) on the 22 development datasets. Names as in \cref{tab:numdevibs}. The C-index of Aalen--Johansen is 0.5 by definition.}
\label{tab:numdevc}
\vskip 0.1in
\centering
\footnotesize
\setlength{\tabcolsep}{4pt}
\begin{tabular}{lcccccccccc}
\toprule
Dataset & \crpfn{} & SurvPFN & SurvivalPFN & Cox & FG & EST & GB & RSF & NFG & DeepHit \\
\midrule
aidssi & 0.546 & 0.534 & \textbf{0.551} & 0.530 & 0.523 & 0.547 & 0.534 & 0.547 & 0.544 & 0.529 \\
bmj\_focus & 0.689 & \textbf{0.691} & 0.689 & 0.687 & 0.685 & 0.673 & 0.665 & 0.655 & 0.605 & 0.657 \\
bmj\_ncr & 0.713 & 0.713 & 0.669 & 0.714 & \textbf{0.715} & 0.701 & 0.699 & 0.676 & 0.601 & 0.640 \\
bmt & \textbf{0.684} & \textbf{0.684} & \textbf{0.684} & \textbf{0.684} & \textbf{0.684} & \textbf{0.684} & \textbf{0.684} & \textbf{0.684} & 0.522 & 0.562 \\
bmtcrr & \textbf{0.614} & 0.606 & 0.600 & 0.595 & 0.591 & 0.585 & 0.602 & 0.561 & 0.564 & 0.546 \\
cgvhd & 0.655 & 0.651 & 0.613 & 0.648 & 0.649 & 0.625 & 0.548 & 0.623 & 0.374 & \textbf{0.660} \\
colon & 0.700 & 0.570 & 0.565 & 0.698 & 0.701 & 0.678 & 0.714 & \textbf{0.731} & 0.580 & 0.642 \\
ebmt2 & 0.610 & 0.576 & 0.519 & 0.623 & 0.624 & 0.593 & 0.589 & 0.592 & 0.575 & \textbf{0.625} \\
flchain & \textbf{0.761} & 0.760 & 0.734 & 0.756 & 0.752 & 0.755 & 0.721 & 0.736 & 0.758 & 0.756 \\
follic & \textbf{0.646} & 0.642 & 0.636 & 0.639 & 0.640 & 0.632 & 0.603 & 0.601 & 0.635 & 0.621 \\
four\_d & \textbf{0.575} & 0.572 & 0.567 & 0.574 & 0.574 & 0.507 & 0.539 & 0.492 & 0.571 & 0.574 \\
framingham & \textbf{0.706} & 0.696 & 0.680 & 0.705 & 0.702 & 0.696 & 0.685 & 0.692 & 0.689 & 0.682 \\
melanoma & \textbf{0.705} & 0.676 & 0.685 & 0.680 & 0.663 & 0.658 & 0.691 & 0.663 & 0.693 & 0.625 \\
mgus2 & \textbf{0.668} & 0.589 & 0.613 & 0.660 & 0.648 & 0.658 & 0.663 & 0.649 & 0.653 & 0.639 \\
nhanes & 0.839 & 0.833 & 0.798 & 0.840 & 0.838 & 0.832 & 0.811 & 0.828 & 0.841 & \textbf{0.842} \\
paquid & \textbf{0.654} & 0.651 & 0.645 & \textbf{0.654} & \textbf{0.654} & 0.618 & 0.641 & 0.581 & 0.653 & 0.644 \\
pbc & \textbf{0.803} & 0.744 & 0.714 & 0.747 & 0.743 & 0.686 & 0.746 & 0.750 & 0.729 & 0.750 \\
rotterdam & \textbf{0.758} & 0.667 & 0.679 & 0.755 & 0.752 & 0.747 & 0.733 & 0.749 & 0.749 & 0.735 \\
sir\_adm & 0.548 & 0.544 & 0.536 & 0.561 & 0.556 & 0.535 & 0.549 & 0.524 & \textbf{0.565} & 0.530 \\
trace & 0.686 & 0.506 & 0.525 & 0.691 & 0.691 & \textbf{0.705} & 0.677 & 0.650 & 0.674 & 0.618 \\
transplant & 0.596 & 0.535 & 0.538 & 0.590 & 0.596 & 0.584 & \textbf{0.601} & 0.563 & 0.577 & 0.583 \\
wihs & \textbf{0.649} & 0.637 & 0.638 & 0.638 & 0.633 & \textbf{0.649} & 0.644 & 0.616 & 0.615 & 0.631 \\
\midrule
Mean & \textbf{0.673} & 0.640 & 0.631 & 0.667 & 0.664 & 0.652 & 0.652 & 0.644 & 0.626 & 0.640 \\
\bottomrule
\end{tabular}
\end{table}

\begin{table}[!htb]
\caption{IBS ($\times100$) and C-index on the 12 held-out datasets. ``Plain'' is \crpfn{} with one context and no inference steps; Cox$_{\mathrm{c}}$ is Cox fitted on the 1{,}600 context rows of \crpfn{}. SurvPFN and SurvivalPFN are applied per cause.}
\label{tab:numext}
\vskip 0.1in
\centering
\footnotesize
\setlength{\tabcolsep}{2.4pt}
\begin{tabular}{lccccccccccccc}
\toprule
 & \multicolumn{7}{c}{IBS $\downarrow$} & \multicolumn{6}{c}{C-index $\uparrow$} \\
\cmidrule(lr){2-8}\cmidrule(lr){9-14}
Dataset & \crpfn{} & Plain & SurvPFN & SurvivalPFN & Cox & Cox$_{\mathrm{c}}$ & AJ & \crpfn{} & Plain & SurvPFN & SurvivalPFN & Cox & Cox$_{\mathrm{c}}$ \\
\midrule
bmt\_copelan & 13.03 & \textbf{13.02} & 13.21 & 13.08 & 14.40 & 14.40 & 13.65 & 0.638 & 0.638 & 0.664 & \textbf{0.669} & 0.608 & 0.608 \\
crash2 & 1.87 & 1.91 & 3.36 & 2.75 & \textbf{1.86} & 1.92 & 2.08 & 0.753 & 0.741 & 0.651 & 0.642 & \textbf{0.760} & 0.700 \\
diabetes\_cx & \textbf{7.58} & 7.60 & 7.74 & 7.76 & 7.63 & 7.63 & 8.03 & 0.654 & \textbf{0.655} & 0.599 & 0.627 & 0.654 & 0.654 \\
divat1 & \textbf{7.03} & 7.05 & 7.16 & 7.64 & 7.06 & 7.08 & 7.13 & 0.646 & 0.640 & 0.560 & 0.563 & \textbf{0.649} & 0.638 \\
epileptic & \textbf{8.93} & 8.94 & 9.02 & 9.21 & \textbf{8.93} & \textbf{8.93} & 8.98 & 0.559 & 0.559 & 0.532 & 0.538 & \textbf{0.562} & \textbf{0.562} \\
hd & \textbf{10.93} & \textbf{10.93} & 10.99 & 11.11 & 10.99 & 10.99 & 11.22 & 0.683 & 0.683 & \textbf{0.686} & 0.665 & 0.674 & 0.674 \\
ist & \textbf{1.98} & 1.99 & 2.11 & 2.19 & \textbf{1.98} & 2.07 & 2.11 & \textbf{0.715} & 0.706 & 0.696 & 0.665 & 0.709 & 0.640 \\
metabric & \textbf{10.87} & 10.90 & 11.21 & 11.20 & 11.08 & 11.08 & 12.42 & \textbf{0.717} & \textbf{0.717} & \textbf{0.717} & 0.695 & 0.709 & 0.709 \\
pbc3 & 5.35 & \textbf{5.33} & 5.74 & 5.59 & 6.26 & 6.26 & 6.58 & \textbf{0.840} & 0.839 & 0.802 & 0.805 & 0.748 & 0.748 \\
prostate\_byar & \textbf{8.74} & \textbf{8.74} & 9.05 & 9.00 & 9.07 & 9.07 & 9.60 & \textbf{0.703} & \textbf{0.703} & 0.677 & 0.675 & 0.676 & 0.676 \\
thoro & \textbf{5.97} & 6.02 & 6.43 & 6.18 & 5.99 & 6.00 & 6.23 & 0.648 & 0.646 & 0.618 & 0.612 & \textbf{0.650} & 0.646 \\
unempdur & \textbf{9.62} & 9.64 & 9.82 & 9.81 & 9.70 & 9.71 & 10.28 & 0.644 & \textbf{0.645} & 0.644 & 0.641 & 0.643 & 0.642 \\
\midrule
Mean & \textbf{7.66} & 7.67 & 7.99 & 7.96 & 7.91 & 7.93 & 8.19 & \textbf{0.683} & 0.681 & 0.654 & 0.650 & 0.670 & 0.658 \\
\bottomrule
\end{tabular}
\end{table}

\begin{table}[!htb]
\caption{Single-event survival (first event of any cause) on the 22 development datasets, plain single-context readout of \crpfn{}. IBS is multiplied by 100. ``Small'' is the 4.4M-parameter \crpfn{}; KM: Kaplan--Meier (C-index 0.5).}
\label{tab:numsedev}
\vskip 0.1in
\centering
\footnotesize
\setlength{\tabcolsep}{3.5pt}
\begin{tabular}{lccccccccccc}
\toprule
 & \multicolumn{6}{c}{IBS $\downarrow$} & \multicolumn{5}{c}{C-index $\uparrow$} \\
\cmidrule(lr){2-7}\cmidrule(lr){8-12}
Dataset & \crpfn{} & Small & SurvPFN & SurvivalPFN & Cox & KM & \crpfn{} & Small & SurvPFN & SurvivalPFN & Cox \\
\midrule
aidssi & 19.89 & 19.87 & 19.99 & \textbf{19.86} & 19.97 & 20.48 & 0.558 & 0.558 & \textbf{0.561} & 0.558 & \textbf{0.561} \\
bmj\_focus & 11.58 & 11.58 & 11.66 & 14.02 & \textbf{11.52} & 12.90 & 0.703 & 0.702 & \textbf{0.705} & 0.567 & 0.701 \\
bmj\_ncr & 9.95 & 9.85 & 10.10 & 10.70 & \textbf{9.82} & 10.59 & 0.695 & 0.695 & 0.691 & 0.673 & \textbf{0.697} \\
bmt & 21.89 & 21.73 & 22.24 & 21.20 & 21.82 & \textbf{21.11} & \textbf{0.550} & \textbf{0.550} & 0.477 & 0.513 & \textbf{0.550} \\
bmtcrr & 19.39 & 19.62 & 19.76 & 20.23 & \textbf{19.34} & 21.23 & 0.632 & 0.631 & \textbf{0.634} & 0.619 & 0.626 \\
cgvhd & 21.96 & 22.10 & 23.22 & 23.63 & 22.65 & \textbf{21.11} & \textbf{0.473} & 0.461 & 0.464 & 0.422 & 0.468 \\
colon & 17.66 & \textbf{17.59} & 17.69 & 17.87 & 17.89 & 19.66 & 0.670 & \textbf{0.674} & 0.665 & 0.656 & 0.663 \\
ebmt2 & 17.81 & 16.94 & 16.71 & 17.72 & \textbf{16.54} & 16.86 & 0.580 & 0.576 & 0.564 & 0.548 & \textbf{0.585} \\
flchain & 8.28 & 8.22 & 9.00 & 8.89 & \textbf{8.15} & 10.82 & \textbf{0.797} & \textbf{0.797} & 0.795 & 0.783 & 0.794 \\
follic & 20.76 & 20.77 & 20.94 & 21.23 & \textbf{20.69} & 21.87 & 0.608 & 0.608 & 0.601 & 0.595 & \textbf{0.612} \\
four\_d & 18.77 & 18.79 & 18.78 & 18.97 & \textbf{18.69} & 19.14 & \textbf{0.583} & 0.582 & 0.580 & 0.579 & 0.582 \\
framingham & 11.98 & 11.89 & 12.26 & 12.98 & \textbf{11.79} & 13.83 & 0.722 & 0.722 & 0.712 & 0.695 & \textbf{0.724} \\
melanoma & 11.30 & \textbf{11.17} & 11.92 & 11.77 & 11.25 & 13.29 & 0.747 & \textbf{0.749} & 0.741 & 0.723 & 0.736 \\
mgus2 & \textbf{17.60} & 17.62 & 17.95 & 17.78 & 17.74 & 20.74 & \textbf{0.689} & 0.687 & 0.685 & 0.669 & 0.681 \\
nhanes & 5.53 & 5.55 & 6.10 & 6.90 & \textbf{5.46} & 7.38 & 0.860 & 0.860 & 0.856 & 0.816 & \textbf{0.861} \\
paquid & 14.53 & 14.51 & 14.68 & 14.72 & \textbf{14.45} & 15.88 & \textbf{0.661} & \textbf{0.661} & \textbf{0.661} & 0.660 & \textbf{0.661} \\
pbc & \textbf{10.60} & 10.61 & 10.77 & 10.81 & 11.50 & 16.70 & 0.810 & 0.811 & \textbf{0.819} & 0.808 & 0.783 \\
rotterdam & 16.90 & 16.94 & \textbf{16.85} & 17.38 & 17.22 & 19.60 & \textbf{0.684} & 0.681 & 0.680 & 0.663 & 0.677 \\
sir\_adm & \textbf{19.10} & 19.13 & 19.52 & 19.31 & 19.33 & 21.12 & 0.571 & 0.566 & \textbf{0.593} & 0.549 & 0.585 \\
trace & 17.39 & 17.46 & 17.94 & 17.78 & \textbf{17.30} & 19.82 & 0.681 & 0.680 & 0.679 & 0.675 & \textbf{0.682} \\
transplant & \textbf{15.56} & 15.57 & 16.27 & 15.66 & 15.58 & 21.57 & \textbf{0.740} & 0.739 & 0.729 & 0.735 & 0.735 \\
wihs & \textbf{18.40} & 18.47 & 18.73 & 18.59 & 18.62 & 21.60 & \textbf{0.671} & \textbf{0.671} & \textbf{0.671} & 0.668 & 0.668 \\
\midrule
Mean & 15.77 & \textbf{15.73} & 16.05 & 16.27 & 15.79 & 17.60 & \textbf{0.667} & 0.666 & 0.662 & 0.644 & 0.665 \\
\bottomrule
\end{tabular}
\end{table}

\begin{table}[!htb]
\caption{Single-event survival on the 22 SurvSet datasets. Columns as in \cref{tab:numsedev}. $\dagger$ used by SurvivalPFN for checkpoint selection; $\ast$ same cohort as a competing-risk dataset of our development benchmark.}
\label{tab:numsess}
\vskip 0.1in
\centering
\footnotesize
\setlength{\tabcolsep}{3.5pt}
\begin{tabular}{lccccccccccc}
\toprule
 & \multicolumn{6}{c}{IBS $\downarrow$} & \multicolumn{5}{c}{C-index $\uparrow$} \\
\cmidrule(lr){2-7}\cmidrule(lr){8-12}
Dataset & \crpfn{} & Small & SurvPFN & SurvivalPFN & Cox & KM & \crpfn{} & Small & SurvPFN & SurvivalPFN & Cox \\
\midrule
Bergamaschi & \textbf{14.42} & 14.46 & 15.21 & 14.81 & 15.46 & 14.78 & 0.613 & 0.608 & \textbf{0.634} & 0.597 & 0.617 \\
breast & 10.32 & \textbf{10.11} & 10.88 & 10.70 & 10.60 & 11.56 & 0.753 & \textbf{0.772} & 0.759 & 0.737 & 0.765 \\
cancer & 19.52 & \textbf{19.42} & 19.90 & 19.96 & 22.52 & 20.66 & 0.632 & \textbf{0.636} & 0.612 & 0.610 & 0.577 \\
cgd & 13.25 & 13.19 & 14.29 & 13.83 & 16.24 & \textbf{13.05} & \textbf{0.557} & 0.555 & 0.511 & 0.467 & 0.515 \\
colon$^\ast$ & 15.58 & \textbf{15.51} & 15.68 & 15.91 & 15.58 & 17.25 & \textbf{0.672} & \textbf{0.672} & 0.661 & 0.666 & 0.669 \\
diabetes & 16.06 & \textbf{15.87} & 16.10 & 15.88 & 15.93 & 15.98 & 0.594 & 0.594 & 0.596 & \textbf{0.599} & 0.587 \\
e1684 & 22.54 & 22.60 & 22.73 & 22.66 & \textbf{22.52} & 22.69 & \textbf{0.550} & 0.545 & 0.533 & 0.533 & 0.547 \\
follic$^\ast$ & 20.78 & 20.81 & 21.01 & 21.47 & \textbf{20.76} & 21.83 & 0.609 & 0.609 & 0.604 & 0.590 & \textbf{0.614} \\
GBSG2 & 15.08 & 15.15 & \textbf{14.92} & 15.20 & 15.56 & 17.37 & 0.690 & 0.693 & \textbf{0.694} & 0.682 & 0.681 \\
glioma$^\dagger$ & 11.66 & 11.83 & 11.38 & 12.23 & \textbf{10.95} & 21.92 & 0.826 & \textbf{0.884} & 0.858 & 0.878 & 0.862 \\
grace$^\dagger$ & \textbf{14.77} & 14.87 & 15.08 & 15.41 & 15.00 & 16.96 & \textbf{0.708} & 0.705 & 0.701 & 0.700 & 0.698 \\
Melanoma$^\ast$ & 9.50 & \textbf{9.45} & 9.85 & 9.80 & 9.58 & 11.42 & 0.757 & \textbf{0.760} & 0.753 & 0.739 & 0.738 \\
mgus & \textbf{15.94} & 16.19 & 17.83 & 16.42 & 16.26 & 20.72 & \textbf{0.716} & 0.713 & 0.695 & 0.709 & 0.709 \\
ova & 19.02 & \textbf{18.96} & 19.23 & 19.04 & 19.15 & 20.99 & \textbf{0.674} & 0.665 & 0.658 & 0.658 & 0.648 \\
ovarian$^\dagger$ & 8.81 & \textbf{8.65} & 9.11 & 12.25 & 10.18 & 14.83 & 0.659 & 0.630 & 0.630 & \textbf{0.680} & 0.630 \\
pbc$^\ast$ & \textbf{11.73} & 11.80 & 12.05 & 12.00 & 12.08 & 15.88 & \textbf{0.777} & 0.774 & 0.771 & 0.773 & 0.768 \\
retinopathy$^\dagger$ & 15.29 & 15.21 & 15.17 & 15.30 & \textbf{15.13} & 15.97 & 0.648 & 0.642 & 0.642 & 0.639 & \textbf{0.652} \\
stagec & 11.83 & 11.93 & \textbf{11.43} & 12.64 & 12.17 & 14.42 & 0.737 & 0.734 & \textbf{0.741} & 0.702 & 0.718 \\
uis$^\dagger$ & 19.96 & \textbf{19.92} & 20.34 & 20.45 & 20.28 & 21.29 & \textbf{0.618} & 0.616 & 0.602 & 0.590 & 0.611 \\
Unemployment & 21.43 & \textbf{21.40} & 21.56 & 21.66 & 21.49 & 21.64 & 0.543 & 0.539 & \textbf{0.554} & 0.536 & 0.546 \\
veteran & 15.76 & 16.04 & 16.10 & \textbf{15.70} & 15.71 & 21.39 & \textbf{0.722} & 0.714 & 0.719 & 0.712 & 0.714 \\
Z243 & 6.64 & 7.89 & 8.07 & 13.77 & \textbf{5.78} & 21.74 & 0.932 & \textbf{0.937} & 0.923 & 0.801 & 0.827 \\
\midrule
Mean & \textbf{14.99} & 15.06 & 15.36 & 15.78 & 15.41 & 17.92 & 0.681 & \textbf{0.682} & 0.675 & 0.664 & 0.668 \\
\bottomrule
\end{tabular}
\end{table}

\end{document}